%% file: main.tex
\documentclass[10pt,letterpaper]{article}
\usepackage[utf8]{inputenc}
\usepackage[T1]{fontenc}
\usepackage[english]{babel}
\usepackage{microtype}
\usepackage{graphicx}
\usepackage{booktabs,multirow,array,tabularx}
\usepackage{amsmath,amssymb,amsthm}
\usepackage{float}
\usepackage{placeins}
\floatstyle{ruled}
\newfloat{algorithm}{tbp}{loa}
\floatname{algorithm}{Algorithm}
\floatstyle{plain}
\usepackage{capt-of}
\usepackage{enumitem}
\usepackage{xcolor}
\usepackage{tikz}
\usetikzlibrary{arrows.meta,positioning,fit,calc}
\usepackage{url}
\usepackage{listings}
\usepackage[numbers,sort&compress]{natbib}
\usepackage[bf,big]{titlesec}
\usepackage{hyperref}
\usepackage{arxiv/ssArxiv}

\definecolor{ddiblue}{RGB}{48,105,168}
\definecolor{dditeal}{RGB}{35,132,130}
\definecolor{ddipurple}{RGB}{110,82,148}
\newtheoremstyle{ddiplain}{}{}{\itshape}{}{\bfseries}{:}{ }{}
\theoremstyle{ddiplain}
\newtheorem{proposition}{Proposition}
\newtheorem{corollary}{Corollary}
\newcommand{\Dgood}{\mathcal D_{\epsilon}}
\newcommand{\Alt}{\operatorname{Alt}_{\epsilon}}
\newcommand{\KL}{D_{\mathrm{KL}}}
\newcommand{\Info}{\mathcal I_{\epsilon}}
\newcommand{\RDC}{\mathfrak R_{\epsilon}}
\newcommand{\Cset}{\mathcal C}
\newcommand{\kl}{\operatorname{kl}}
\newcommand{\ind}{\mathbf 1}
\newcommand{\lead}[1]{\textbf{#1:}\enspace}
\newcommand{\suppref}[1]{Section~\ref{#1}}

\title{What Must Be Learned to Adapt?\\
Decision-Directed Identification Under Environment Shift}
\author{Amit Thakur \qquad Mukesh Singhal \\
University of California, Merced, USA \\
\texttt{athakur5@ucmerced.edu} \qquad \texttt{msinghal@ucmerced.edu}}
\hypersetup{
  pdftitle={What Must Be Learned to Adapt? Decision-Directed Identification Under Environment Shift},
  pdfauthor={Amit Thakur and Mukesh Singhal},
  pdfsubject={Decision-directed identification and controller selection under environment shift},
  pdfkeywords={transfer learning, sequential testing, system identification, robot learning, sample complexity}
}

\begin{document}
\maketitle
\vspace{-25pt}

\begin{abstract}
A robot may be able to choose a controller before it knows how its environment has changed.
We call the problem of learning just enough to make that choice \emph{decision-directed
identification}. For each proposed decision, we characterize the environments in which
its loss would exceed a specified tolerance. These alternatives yield a finite-confidence
lower bound on the expected number of diagnostic probes, even when every pair of environments
shares an acceptable decision and the full set shares none. Decision-Directed Adaptation
(DDA) stops when one decision is acceptable in every plausible environment. In two controlled
problems, a pairwise variant uses 41\% and 63\% fewer probes than random selection.
Across eight simulated PickCube shifts, greedy DDA uses the fewest online steps among seven
selectors (20.60 on average). In 82.6\% of 512 trials, it selects a controller within five
percentage points of the best in the library. A tuned fixed sequence reaches 89.1\% at
21.14 steps. Planning ahead improves expected acceptability in the fitted model. On three
unmodeled shifts, DDA returns a controller in 101 of 192 trials, and every return misses
the tolerance. Reliable early stopping depends on how well calibration covers deployment.
\end{abstract}

\section{Introduction}
\label{sec:intro}

A robot that moves cubes to a goal arrives at a new workstation. Its arm moves less than expected.
Commands may have been rescaled, some observations may be missing, or the actuator may be
responding late. The robot has a library of trained controllers and can run short diagnostic trials,
which we call \emph{probes}. Which of these explanations must it distinguish before it can choose
a controller?

Table~\ref{tab:worked-example} illustrates the choice. The controller trained with missing
observations succeeds on 98.0\% of calibration episodes under reduced command scale and
96.7\% under observation dropout. In both cases it is within five percentage points of the best
controller available. Under a four-step delay, its success falls to 5.9\%. Among these three
possibilities, ruling out the delay is enough to select the dropout controller. A probe that
distinguishes scaling from dropout would still tell us something about the station, but it would
leave the choice unchanged.

\begin{table}[!htbp]
\centering
\caption{PickCube calibration success (\%) for three of nine controllers. Bold entries are within
five percentage points of the best controller in the full library on that shift.
The delay controller observes recent commands. Table~\ref{tab:robot-decision-matrix}
gives all nine columns.}
\label{tab:worked-example}
\small
\setlength{\tabcolsep}{4.2pt}
\begin{tabular*}{.94\linewidth}{@{\extracolsep{\fill}}lrrr@{}}
\toprule
Shift & Scale policy & Dropout policy & Delay policy (history) \\
\midrule
Commands scaled to $75\%$ & \textbf{100.0} & \textbf{98.0} & 5.7 \\
Missing readings (dropout) & 67.0 & \textbf{96.7} & 20.1 \\
Four-step command delay & 1.6 & 5.9 & \textbf{80.7} \\
\bottomrule
\end{tabular*}
\end{table}

We call this problem \emph{decision-directed identification} (DDI). A proposed decision determines
which environments matter. Prior information can remove some of those environments before
deployment. The remaining alternatives determine which observations can change the choice. This view makes
the role of a representation precise. It can discard a large source of variation at no cost to the
decision, or hide a small change that makes the decision impossible to recover.

We develop a lower bound for this problem using the event that a learner returns a particular
acceptable decision. This choice of event matters when acceptable sets overlap. We then introduce
Decision-Directed Adaptation (DDA), which checks for a decision shared by all plausible environments
after each probe. The stopping rule can be paired with several probe selectors, including a fixed
schedule. This separation lets us ask two different questions. When can the learner stop identifying
the environment? When does choosing the next probe adaptively improve the final decision?

The distinction is visible in simulation. In all 256 live PickCube trials without command delay,
greedy DDA returned an acceptable controller after one probe while \emph{two} shifts were still
plausible. In the delayed trials, the order of subsequent probes mattered. A fixed sequence
selected on calibration data overtook greedy DDA in the last round. We examine that reversal,
the cost of preparing the library, and the errors that arise when the calibration model misses
a shift.

\section{Decision-directed identification}
\label{sec:formulation}
\subsection{Decisions and alternatives}

Let $\theta$ denote the deployment environment, or \emph{target}. The learner has a finite
decision set $\mathcal D$ and incurs loss $L_\theta(d)$ for choosing $d$. In the robot experiments,
a decision selects a controller and its loss is one minus the probability of task success.
For tolerance $\epsilon\geq 0$, define the minimum loss and the set of acceptable decisions by
\begin{equation}
 L_\theta^\star=\min_{d'\in\mathcal D}L_\theta(d'),
 \qquad
 \Dgood(\theta)=\{d\in\mathcal D:L_\theta(d)\leq L_\theta^\star+\epsilon\}.
 \label{eq:good}
\end{equation}
An $\epsilon$-good controller can still have low success if the entire library performs poorly.
We therefore measure both relative acceptability and absolute task success.

The source information $Z=z$ can include trained policies, earlier measurements, and a model
of possible shifts. It restricts the original family $\Theta$ to the compatible targets $\Theta_z$.
We condition on $z$ and assume $\theta\in\Theta_z$ (Table~\ref{tab:assumptions}). At round $t$, the learner selects $a_t\in\mathcal A$ using the
previous history and observes $Y_t$. Conditional on that history and $a_t$, the outcome has law
$P_\theta^{a_t}$. The fixed-confidence problem is to stop after $\tau$ probes and return
$\hat d$ with $\Pr_\theta\{\hat d\in\Dgood(\theta)\}\geq 1-\delta$ for every $\theta\in\Theta_z$.

A learner that often returns $d$ on one target must rarely return it on any compatible target
where it fails. Those targets form the \emph{decision-specific alternative set}
\begin{equation}
 \Alt(d;z)=\{\theta'\in\Theta_z:d\notin\Dgood(\theta')\}.
 \label{eq:decision-alt}
\end{equation}
For example, let the acceptable sets of three targets be $\{a,b\}$, $\{b,c\}$, and $\{a,c\}$.
Every pair shares an option, but each possible output fails somewhere. Returning $a$ requires
evidence against the second target, returning $b$ against the third, and returning $c$ against
the first. No randomized choice without probes succeeds with probability greater than $2/3$
on all three. A test based only on pairs with disjoint acceptable sets would find no conflict.

\subsection{Evidence per probe}

A probe $a$ supplies $\KL(P_\theta^a\Vert P_{\theta'}^a)$ nats of expected log-likelihood
evidence for $\theta$ against $\theta'$. For example, if a binary outcome has probability
$0.8$ under $\theta$ and $0.2$ under $\theta'$, the two log-likelihood ratios are $\log 4$
and $-\log 4$. Their expectation under $\theta$ is $0.6\log 4$. We use natural logarithms.

Let $w$ be a probability distribution over probes. For a given decision, the alternative with
the smallest weighted divergence limits the rate at which the learner can distinguish that
decision from an error. Optimizing over probe allocations and then over acceptable decisions
gives the \emph{information radius}
\begin{equation}
 \Info(\theta\mid z)=
 \max_{d\in\Dgood(\theta)}
 \ \sup_{w\in\Delta(\mathcal A)}
 \ \inf_{\theta'\in\Alt(d;z)}
 \sum_{a\in\mathcal A}w(a)\KL(P_\theta^a\Vert P_{\theta'}^a).
 \label{eq:radius}
\end{equation}
This is an oracle rate evaluated at the true target. The learner has to choose its probes before
it knows that target. Write $\RDC(\theta\mid z)=1/\Info(\theta\mid z)$, with
$\inf\varnothing=+\infty$, $1/\infty=0$, and $1/0=+\infty$. A decision with no alternatives
needs no further evidence.

\begin{table}[!htbp]
\centering
\caption{Assumptions behind the analysis and their counterparts in the live PickCube experiment.}
\label{tab:assumptions}
\small
\begin{tabularx}{.985\linewidth}{@{}>{\raggedright\arraybackslash}p{.31\linewidth}>{\raggedright\arraybackslash}X@{}}
\toprule
Analytical assumption & Implementation in simulation\\
\midrule
Finite candidates, decisions and probes & Eight candidate shifts and nine controller configurations. Each controller also defines a probe.\\
True target in $\Theta_z$ & The live study uses the eight modeled shifts. Three further shifts test what happens outside this family.\\
Fixed conditional probe laws & A probe starts from a fresh reset. Calibration rollouts estimate its discrete outcome law for each target.\\
Known acceptable sets and valid confidence sets & The robot uses estimated success rates and fitted likelihoods. Separate episodes measure the resulting decision errors.\\
\bottomrule
\end{tabularx}
\end{table}

\subsection{A lower bound on the number of probes}

\begin{proposition}[Decision-specific lower bound]\label{prop:lower}
Suppose $\Theta_z$, $\mathcal A$, and $\mathcal D$ are finite, the conditional probe laws
are fixed, and all pairwise probe KL divergences are finite. Let a sequential learner return
an $\epsilon$-good decision with probability at least $1-\delta$ on every compatible target.
For $m_\theta=|\Dgood(\theta)|$ and $0<\delta<1/(m_\theta+1)$,
\begin{equation}
 \mathbb E_\theta[\tau]\ \geq\
 \frac{\kl\big((1-\delta)/m_\theta,\delta\big)}
      {\Info(\theta\mid z)}
 \qquad\text{if }0<\Info(\theta\mid z)<\infty.
 \label{eq:lower}
\end{equation}
If $\Info(\theta\mid z)=0$ under the same condition on $\delta$, no such learner has
finite expected stopping time at $\theta$.
\end{proposition}

Here $\kl$ denotes binary relative entropy. Even if the learner randomizes among acceptable
outputs, some $d$ must receive probability at least $(1-\delta)/m_\theta$. Under each of its
alternatives, the same event has probability at most $\delta$. A stopped change of measure
bounds this gap using the expected probe counts (\suppref{app:proofs}). The factor $m_\theta$
can weaken the bound when many decisions are acceptable.

\begin{corollary}[Sufficiency and monotonicity]\label{cor:sufficiency}
A single fixed decision works on every compatible target if and only if
$\bigcap_{\theta\in\Theta_z}\Dgood(\theta)\ne\varnothing$.
If $\Theta_{z_1}\subseteq\Theta_{z_2}$ and the probe laws, decisions, and losses are unchanged,
then $\RDC(\theta\mid z_1)\leq\RDC(\theta\mid z_2)$ for every $\theta\in\Theta_{z_1}$.
\end{corollary}

In Table~\ref{tab:worked-example}, prior knowledge that excludes delay makes a zero-probe
choice possible among the remaining two shifts. If the robot must run a trial to establish that
fact, the trial counts toward its interaction cost.

\clearpage
\section{Decision-Directed Adaptation}
\label{sec:algorithm}

\lead{Updating plausible targets}
DDA initializes the log-likelihood scores to zero and updates them by
$\ell_t(\theta)=\ell_{t-1}(\theta)+\log p_\theta(Y_t\mid a_t)$, where $p_\theta$ is the
probe likelihood. The normalized weights $\pi_t(\theta)\propto\exp(\ell_t(\theta))$ predict
future outcomes. For a cutoff $\beta_t$, define the plausible set and its common decisions by
\begin{equation}
 \Cset_t=\left\{\theta\in\Theta_z:\ell_t(\theta)\geq
       \max_{\vartheta\in\Theta_z}\ell_t(\vartheta)-\beta_t\right\},
 \qquad
 G(C)=\bigcap_{\theta\in C}\Dgood(\theta).
 \label{eq:confidence}
\end{equation}

\lead{Stopping}
If $G(\Cset_t)$ is nonempty, DDA returns one of its members. We call this output a
\emph{certificate} because it passes the common-decision test under the model. In the three-set
example, removing the third target leaves $b$ in the intersection. The learner can then stop
while the first two targets are still plausible. If the budget expires with an empty intersection,
the robot abstains.

For $K=|\Theta_z|>1$, the fixed cutoff $\beta=\log((K-1)/\delta)$ keeps the true target in
$\Cset_t$ simultaneously for all rounds with probability at least $1-\delta$ under the known
laws and equal initial scores (\suppref{app:coverage}). With known losses and a correctly
specified family, the probability of \emph{returning a wrong decision} is then at most $\delta$.
A budget can still force abstention. Proposition~\ref{prop:lower} requires a high probability of
returning a good decision, a stronger condition. In the robot study we estimate both the laws
and losses, so we measure errors and abstentions separately.

\lead{Choosing a probe}
For each probe $a$ and possible outcome $y$, let $\Cset_{t+1}(a,y)$ be the plausible set
after that hypothetical update. The greedy selector maximizes the predictive probability of
obtaining a certificate on the next round. For discrete outcomes it selects
\begin{equation}
 a_{t+1}\in\arg\max_{a\in\mathcal A}
 \sum_y\underbrace{\left[\sum_{\theta\in\Theta_z}\pi_t(\theta)p_\theta(y\mid a)\right]}_
 {\text{predictive probability of }y}
 \ind\!\left\{G\big(\Cset_{t+1}(a,y)\big)\ne\varnothing\right\}.
 \label{eq:dda}
\end{equation}
Algorithm~\ref{alg:dda} uses all compatible targets for prediction. The cutoff determines which
targets must agree on a decision. Ties favor the probe with the highest expected probability of
an acceptable choice after observing the outcome (\suppref{app:selectors}).

\begin{algorithm}[!htbp]
\caption{Greedy DDA with a budget of $B$ probes}
\label{alg:dda}
\small
\begin{minipage}{.98\linewidth}
\begin{enumerate}[leftmargin=2em,label=\arabic*.,nosep,topsep=2pt]
\item Initialize $\ell_0(\theta)=0$ for every $\theta\in\Theta_z$ and set $t=0$.
\item Form $\Cset_t$ and $G(\Cset_t)$ using Eq.~\eqref{eq:confidence}.
If $G(\Cset_t)\ne\varnothing$, return a decision in it.
\item If $t=B$, abstain. Otherwise select $a_{t+1}$ by Eq.~\eqref{eq:dda} and observe $Y_{t+1}$.
\item Add $\log p_\theta(Y_{t+1}\mid a_{t+1})$ to each target's score, increment $t$, and return to step 2.
\end{enumerate}
\end{minipage}
\end{algorithm}

The stopping rule also admits other probe selectors. In the controlled problems, \emph{pairwise
DDA} maximizes the weakest symmetric KL separation among plausible target pairs with disjoint
acceptable sets. This criterion has no conflicting pair to score in the three-set example.
Greedy DDA checks the full intersection and can score a probe there. Neither selector is known
to attain the lower bound.

\section{Related work}
\label{sec:related}

\lead{Sequential testing and multiple correct answers}
Sequential experiment design studies how to collect evidence against competing hypotheses
\citep{chernoff1959}. Fixed-confidence best-arm identification relates expected sample counts to
the divergence between observation laws \citep{garivier2016,kaufmann2016}. Pure exploration
with multiple correct answers is the closest formulation to ours \citep{degenne2019multiple}.
We use the same change-of-measure principle. Conditioning on source information and defining
alternatives for each controller makes explicit which distinctions still matter after transfer.

\lead{Information for control}
Information-directed sampling relates information acquisition to the decision it informs
\citep{russo2014}. The Decision-Estimation Coefficient characterizes broader classes of interactive
learning problems \citep{foster2021,foster2023}. Value equivalence and bisimulation compare
models or states through their consequences for control \citep{grimm2020,ferns2004,tao2025gbsm}.
Here a probe is useful to the extent that its outcomes can separate a proposed controller from
the environments that invalidate it.

\lead{Transfer and adaptation}
Transfer learning, meta-learning, latent context inference, and domain randomization offer
ways to reuse training across tasks \citep{taylor2009,zhu2020,finn2017,rakelly2019,tobin2017}.
Related work studies the features that support transfer in prediction
\citep{jonesmccormick2025,tahir2025} and robot learning across viewpoints and embodiments
\citep{chen2025rovi,doshi2025crossformer}. We take the resulting library and prior information
as given and study the interactions needed to choose among its controllers.

\section{Controlled experiments}
\label{sec:controlled}

We first study two problems with known losses and probe distributions. Each contains a nuisance
variable that affects observations but leaves the optimal decision unchanged. All selectors use
the same likelihood update, plausible set, and common-decision test within each problem. We
count all probes, including those in trials that reach the cap. Table~\ref{tab:controlled-main}
shows the results with all targets initially plausible. Sections~\ref{app:algorithm}
and~\ref{app:experiments} give the probe laws, source conditions, and trial counts.

\begin{table}[!htbp]
\centering
\caption{Mean probes per trial with no prior restriction on the target. The lowest mean in each
row is in bold. System ID separates all plausible pairs. Total information weights pairs by
their posterior probabilities.}
\label{tab:controlled-main}
\small
\setlength{\tabcolsep}{4.2pt}
\begin{tabular*}{.95\linewidth}{@{\extracolsep{\fill}}lrrrrr@{}}
\toprule
Problem & Pairwise DDA & Random & Round robin & System ID & Total information\\
\midrule
Finite nuisance & \textbf{26.62} & 45.17 & 45.31 & 79.42 & 240.29\\
Linear control & \textbf{8.20} & 22.33 & 20.93 & 40.66 & 9.36\\
\bottomrule
\end{tabular*}
\end{table}

\lead{A finite decision problem}
A binary label determines the correct decision. Three Bernoulli probes measure an eight-valued
nuisance, the decision label with a small nuisance effect, or a mixture of the two. A probe can
separate many hypotheses by identifying the nuisance alone. The total-information selector
takes 240.29 probes on average, close to the cap of 250. Pairwise DDA uses 26.62 probes,
41\% fewer than random selection. Revealing the nuisance in advance brings this mean down to
24.11. Revealing the decision label eliminates the need to probe.

\lead{Linear control}
The learner selects a feedback gain for a scalar dynamical system. The dynamics coefficient
determines which gain minimizes the control cost. Again, the learner can measure the relevant
coordinate, a nuisance, or a mixture. Here the mixed probe gives useful evidence about the
gain. At $\epsilon=0.01$, total information takes 9.36 probes, close to the 8.20 used by pairwise
DDA. Random selection takes 22.33, so the reduction relative to random is 63\%.

\lead{Distance and representation}
The first two rows of Table~\ref{tab:counterexamples} compare candidate pairs at different
distances from the source. The nearby candidates lie on opposite sides of a decision boundary.
The distant candidates share a decision. In the second construction, replacing the feature that
encodes the decision with a constant leaves the nuisance observable. Targets requiring opposite
decisions then induce identical probe laws. Even after exhausting the budget, the learner can
only guess the decision label.

\begin{table}[!htbp]
\centering
\caption{Two ways that shift size and retained information can mislead. Distance is measured from
the source to each candidate. In the representation experiment, correctness includes the
fallback choice made at the probe cap.}
\label{tab:counterexamples}
\small
\setlength{\tabcolsep}{4.2pt}
\begin{tabular*}{.91\linewidth}{@{\extracolsep{\fill}}llrr@{}}
\toprule
Construction & Condition & Target probes & Correct (\%)\\
\midrule
Distance & near, distance $0.05$ & 152.86 & 99.98\\
Distance & far, distance $10.05$ & \textbf{0.00} & \textbf{100.00}\\
Representation & decision feature retained & \textbf{1.23} & \textbf{99.98}\\
Representation & nuisance feature only & 100.00 (cap) & 50.00\\
\bottomrule
\end{tabular*}
\end{table}

\FloatBarrier
\section{Controller selection in PickCube}
\label{sec:robot}
\subsection{Experimental design}
\label{sec:robot-design}

In the ManiSkill PickCube simulator~\citep{tao2024}, an XArm6-Robotiq arm has up to 50 steps
to place a cube at a goal. The library contains seven XArm controllers trained from scratch for
different shifts and one pretrained Panda controller in two action-history configurations.
Each of these nine configurations can serve as a diagnostic probe or as the controller chosen
for deployment. The probe and the final choice may differ.

The live experiment crosses two command scales ($0.75$ and $1$), two observation dropout
rates ($0$ and $0.10$), and two command delays ($0$ and $4$ steps). No controller is acceptable
across all eight shifts in calibration. A separate replay experiment uses seven shifts, including
noisy observations and a randomized interface. We fit the two experiments separately.

\begin{figure}[!htbp]
\centering
\begin{tikzpicture}[
 cell/.style={rounded corners=2pt,align=center,minimum height=11mm,text width=4.18cm,
   inner sep=3pt,font=\small,line width=.6pt},
 head/.style={font=\small\bfseries},
 arrow/.style={-{Latex[length=2mm,width=1.4mm]},draw=black!68,line width=.65pt}]
\node[head,text=ddiblue!80!black] at (0,0) {1. Calibration};
\node[head,text=dditeal!80!black] at (5.47,0) {2. Live selection};
\node[head,text=ddipurple!80!black] at (10.94,0) {3. Held-out scoring};
\node[cell,draw=ddiblue,fill=ddiblue!6] (fit) at (0,-.95)
 {Run the library controllers\\on known shifts};
\node[cell,draw=dditeal,fill=dditeal!6] (run) at (5.47,-.95)
 {Run one 12-step probe\\from a fresh reset};
\node[cell,draw=ddipurple,fill=ddipurple!6] (score) at (10.94,-.95)
 {Estimate task success on\\separate 50-step episodes};
\node[cell,draw=ddiblue,fill=ddiblue!6] (freeze) at (0,-2.60)
 {Freeze success estimates\\and probe likelihoods};
\node[cell,draw=dditeal,fill=dditeal!6] (stop) at (5.47,-2.60)
 {Update plausible shifts.\\Select, repeat, or abstain.};
\node[cell,draw=ddipurple,fill=ddipurple!6] (eval) at (10.94,-2.60)
 {Compare the selected policy\\with the best in the library};
\draw[arrow] (fit) -- (freeze);
\draw[arrow] (run) -- (stop);
\draw[arrow] (score) -- (eval);
\draw[arrow] (freeze) -- (stop);
\draw[arrow] (stop) -- (eval);
\draw[arrow] ([yshift=2.4mm]stop.east) -- ++(.39,0) |- (run.east);
\end{tikzpicture}
\caption{The live PickCube protocol. Calibration provides the estimates used by all selectors.
A trial allows at most three probes. The scoring episodes remain hidden until every selector
has recorded its decisions.}
\label{fig:experiment}
\end{figure}
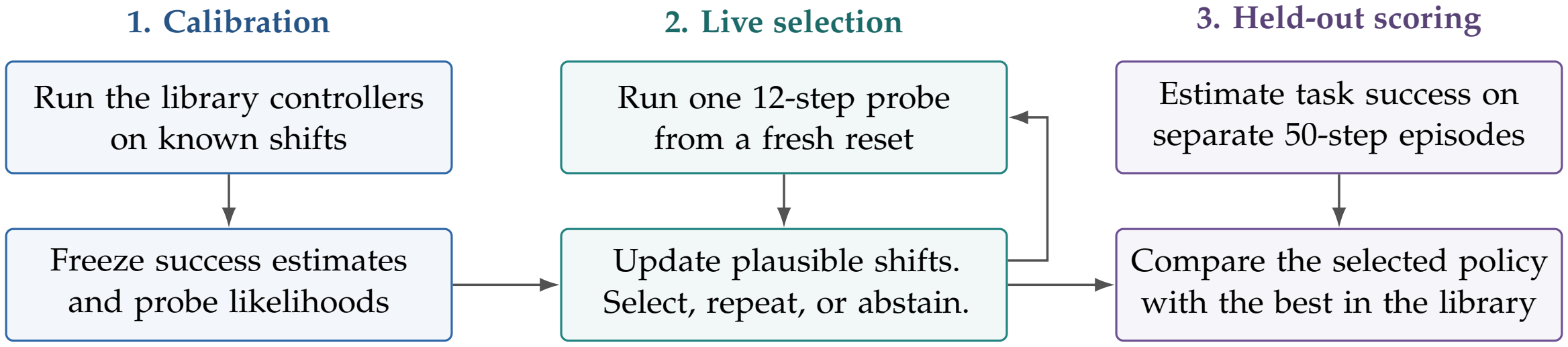

\lead{Calibration}
Figure~\ref{fig:experiment} separates the data used to choose a controller from those used
to evaluate it. For each shift and controller we estimate success using 256 calibration episodes
in the compound study and 512 in the replay. Each probe runs a controller for 12 steps from a
reset. A classifier maps rewards, commands, and changes in observations to a shift label.
We estimate the probability of each label under each shift and probe using a separate
calibration split. The predicted label is a noisy observation. DDA updates the likelihood of
every candidate, allowing several shifts to remain plausible.

\lead{Scoring}
A held-out bank of 1,024 deployment episodes per shift and controller estimates the success
of each choice. A return is \emph{acceptable} if its estimated success is within five percentage
points of the highest held-out estimate on that shift. A return outside this tolerance is
\emph{wrong}. A trial that exhausts its budget without a certificate is \emph{unresolved}.
We also count trials in which the selected controller reaches at least 70\% absolute success.
All rates use the full trial count as the denominator.

\clearpage
\subsection{What changes when the selector can look ahead?}
\label{sec:robot-probing}

Each selector receives 64 live trials per shift, for 512 trials with up to three probes each.
When two selectors request the same probe on the same trial and round, they share the rollout.
All use the same likelihoods, cutoff, stopping rule, and final controller tie-breaker. Uniform
random and round robin ignore the observations when choosing probes. Information gain targets
the entropy of the shift label. Full identification maximizes the expected probability of
naming the correct shift. Calibration selects two fixed alternatives. One repeats the best
first probe, the controller trained for a two-step delay. The other uses the best three-probe sequence,
which repeats the dropout controller.

\begin{table}[!htbp]
\centering
\caption{Live PickCube results across eight compound shifts, with 512 trials per selector.
Mean steps count online diagnostics only. The last column gives the fraction of trials
in which the chosen controller reaches at least 70\% held-out task success. Bold indicates
the lowest cost and the highest rates of acceptable choices and of reaching 70\% success.}
\label{tab:robot-live}
\small
\setlength{\tabcolsep}{3.1pt}
\begin{tabular*}{.99\linewidth}{@{\extracolsep{\fill}}lrrrrr@{}}
\toprule
Probe selector & Mean steps & Acceptable & Wrong & Unresolved & $\geq 70\%$ \\
\midrule
Greedy DDA & \textbf{20.60} & 82.6\% & 0.2\% & 17.2\% & 73.4\% \\
Uniform random & 22.29 & 81.1\% & 0.0\% & 18.9\% & \textbf{73.6\%} \\
Round robin & 24.38 & 77.1\% & 0.0\% & 22.9\% & 71.9\% \\
Information gain & 24.52 & 77.7\% & 0.0\% & 22.3\% & 72.9\% \\
Full identification & 24.52 & 78.5\% & 0.0\% & 21.5\% & 72.9\% \\
Best first probe repeated & 21.35 & 73.4\% & 0.6\% & 26.0\% & 73.4\% \\
Tuned fixed sequence & 21.14 & \textbf{89.1\%} & 0.6\% & 10.4\% & 73.4\% \\
\bottomrule
\end{tabular*}
\end{table}

\lead{Online cost and choice quality}
Greedy DDA has the lowest mean cost, 20.60 simulator steps (Table~\ref{tab:robot-live}).
It returns 423 acceptable decisions, one wrong decision, and 88 abstentions. Relative to random
selection, it saves 7.6\% of online steps and makes eight more acceptable choices. Its
acceptability also exceeds that of round robin, information gain, and full identification.
For every selector, abstentions account for most trials without an acceptable decision.

\begin{figure}[!htbp]
\centering
\includegraphics[width=.79\linewidth]{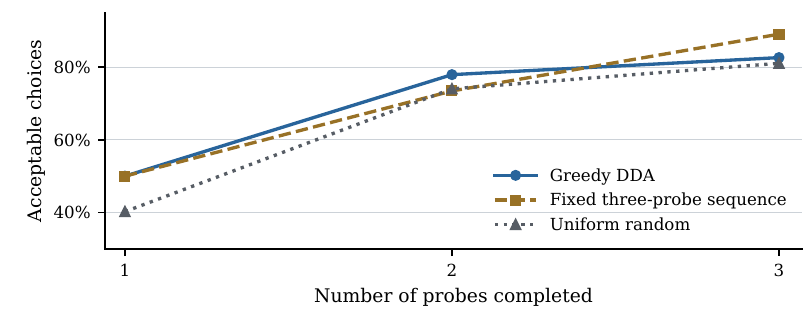}
\caption{Cumulative acceptable decisions after each live probe round, divided by 512.
Greedy DDA leads the tuned sequence after two probes (399 versus 376). In the third
round the sequence adds 80 acceptable decisions and greedy DDA adds 24.}
\label{fig:budget}
\end{figure}

\lead{The last probe reverses the ranking}
Greedy DDA and the tuned sequence start with the same probe. Each makes 256 acceptable
choices immediately, covering all four shifts without delay. By the end of the second round,
greedy DDA leads by 23 choices. The third round changes the result
(Figure~\ref{fig:budget}). The fixed sequence finishes with 456 acceptable choices at 21.14
mean steps. It succeeds on 62 trials where DDA fails, while DDA succeeds on 29 where the
fixed sequence fails. Both select a controller with at least 70\% task success in 376 trials.

One shift accounts for more than the net difference of 33 choices. With scale $0.75$, dropout
$0.10$, and delay $4$, each selector spends 35.63 steps on average. On all 63 trials that
continue past the first probe, greedy DDA switches to the four-step delay controller for both
remaining probes. The fixed sequence continues with the dropout controller. DDA abstains
63 times and returns one wrong choice. The fixed sequence makes 46 acceptable choices.
Even the best controller succeeds only 36.4\% of the time on this shift. At scale $1$ with
the same dropout and delay, DDA leads 47 to 34 (Table~\ref{tab:compound-by-target}).

\lead{Planning under the fitted model}
We enumerate the probe tree to maximize the probability of an acceptable certificate by
the third round, holding the stopping and controller selection rules fixed. Exact planning
reaches 91.39\% expected acceptability, compared with 83.74\% for greedy DDA and 88.54\%
for the best fixed sequence. Both adaptive selectors average 20.47 modeled steps. On the shift
where greedy DDA made no acceptable live choice, its modeled probability is below 0.01\%,
compared with 67.0\% for the planner. These are predictions under fitted outcome laws and
calibration losses. The planner was evaluated by enumeration only, and the tree grows
exponentially with the probe budget (\suppref{app:planning}).

\lead{Evidence rates}
Fitted decision radii range from 1.342 to 5.194 nats per 12-step probe. The minimum occurs at
scale $0.75$ with dropout and delay. Removing the delay raises the radius to 5.019, compared
with 1.528 for identifying the exact shift. The decision can be easier to establish because the
same controller works on several shifts. Eight targets and a three-probe cap provide little
resolution for testing how these oracle rates predict actual stopping times.

\subsection{When one probe suffices and calibration fails}
\label{sec:replay}

In the seven-shift replay, greedy DDA and four other selectors stop after one probe in every
trial and return 300 acceptable choices out of 350. Random selection returns 283 at a mean
cost of 14.57 steps (Table~\ref{tab:robot-probing}). The short stopping times conceal a
systematic error. All 50 DDA failures occur on the randomized interface. On that shift the
dropout controller trails the best controller by two percentage points in calibration but by
10.1 points in held-out evaluation (41.2\% versus 51.3\%). In 35 of those trials the true target
remains plausible throughout. Even perfect target retention cannot fix an incorrect estimate
of which controllers are acceptable.

\subsection{Preparation and fine-tuning costs}
\label{sec:costs}

The live study uses 921,600 steps to estimate controller success and 442,368 to fit the probe
model. The total of 1,363,968 steps is 13.6\% of the 9,994,240 training steps in one fine-tuning
run. The seven-shift calibration uses 1,999,872 steps, or 20.0\% of a run. Both studies reuse
the same library. Selecting its checkpoints cost 1,382,400 steps, and the 27 scratch runs had
a combined training budget of 269,844,480 steps, excluding source training and validation.
Building this library for a single deployment can cost more than fine-tuning. The online
comparison is most relevant when the library and calibration data can be reused.

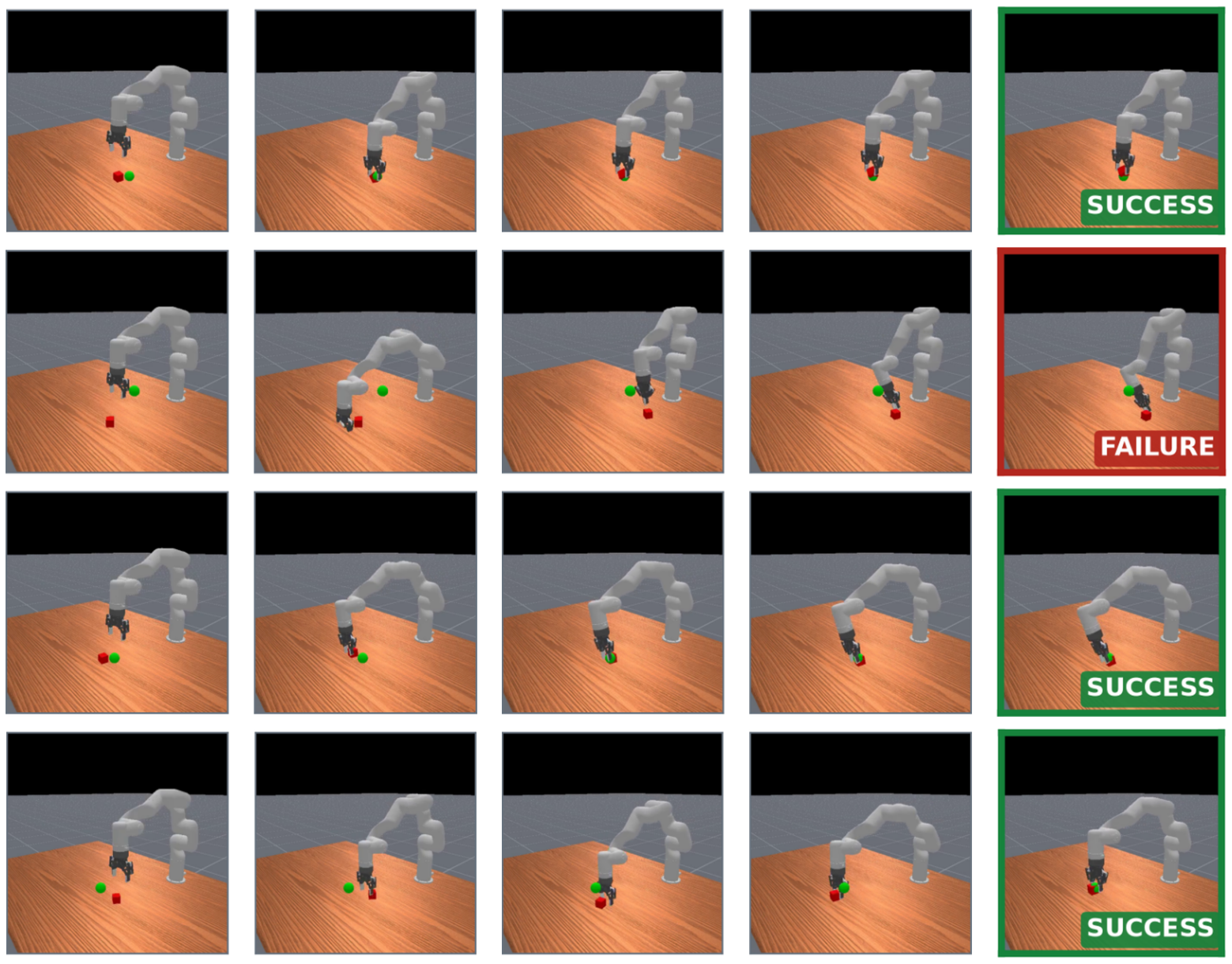
\begin{figure}[!htbp]
\centering
\input{figures/rollouts}
\caption{PickCube trajectories from the policy training study. Each row follows one episode.
The percentages are mean success across the policies evaluated in that condition
(Table~\ref{tab:robot-main}). The colored labels show the outcomes of the individual episodes.}
\label{fig:rollouts}
\end{figure}

\lead{Role of action history}
Figure~\ref{fig:rollouts} illustrates why the controller library matters. With a four-step delay,
mean success across policies trained from scratch increases from 1.6\% to 52.7\% when the
controller observes recent actions. Only three scratch runs contribute to each mean, and the
policy-level interval for the history condition spans $[0,1]$. The comparison describes these
trained controllers and leaves substantial uncertainty about new training runs.

\lead{Comparison at a common task threshold}
We fine-tune a pretrained Panda controller that observes four recent actions with proximal
policy optimization (PPO)~\citep{schulman2017}. Each of three shifts receives three training
runs, with 9,994,240 training steps and 83,200 validation steps per run.
We evaluate the initialization and confirm the first validation crossing of 70\% success on
fresh episodes (\suppref{app:ppo}).

\begin{table}[!htbp]
\centering
\caption{Reaching 70\% task success. The library column gives the best held-out success for each
shift. The PPO columns show the range of peak validation success and the number of runs reaching
the threshold. The last column counts DDA trials selecting a controller at or above the same
threshold.}
\label{tab:ppo-match}
\small
\setlength{\tabcolsep}{3pt}
\begin{tabular*}{.98\linewidth}{@{\extracolsep{\fill}}lrrrr@{}}
\toprule
Shift (scale, dropout, delay) & Best in library & Peak PPO success & PPO runs & DDA trials \\
\midrule
$0.75$, $0$, $0$   & $100.0\%$ & $100.0\%$ & $3/3$ at start & $64/64$ \\
$1.00$, $0$, $4$   & $79.4\%$ & $3.1$--$60.9\%$ & $0/3$ & $60/64$ \\
$0.75$, $0.10$, $4$ & $36.4\%$ & $3.1$--$20.3\%$ & $0/3$ & $0/64$ \\
\bottomrule
\end{tabular*}
\end{table}

At reduced scale with no dropout or delay, the starting policy already qualifies in every run
(Table~\ref{tab:ppo-match}). Confirmation success ranges from 96.4\% to 97.5\%. The initial
64-episode validation alone consumes 3,200 target steps per run. At full scale with four-step
delay, greedy DDA reaches the threshold in 60 of 64 trials and none of the PPO runs reaches
it. At reduced scale with both dropout and delay, neither approach reaches 70\%. These
outcomes do not support a finite speedup estimate at matched success on the delayed shifts.

\subsection{Shifts outside the candidate family}
\label{sec:unseen}

We freeze the eight-shift model and replay probes from three unlisted shifts. A separate bank
of 512 episodes per shift and policy provides the success estimates. We also evaluate a filter
that abstains after the first probe if the trajectory is unusually far from the calibration
examples of every known shift. We set the cutoff before scoring these trials
(\suppref{app:gate}).

\begin{table}[H]
\centering
\caption{Wrong controller returns before and after applying the first-probe filter. Each unlisted
shift has 64 replay trials. The in-family comparison uses the 512 recorded live trials.}
\label{tab:robot-robust}
\small
\setlength{\tabcolsep}{4.2pt}
\begin{tabular*}{.98\linewidth}{@{\extracolsep{\fill}}lrrr@{}}
\toprule
Test condition & Best in library & Wrong without filter & Wrong with filter \\
\midrule
Intermediate shift & $77.9\%$ & 35 & 34 \\
Eight-step delay & $17.8\%$ & 64 & 11 \\
Compound shift plus noise & $10.2\%$ & 2 & 2 \\
\midrule
All three unseen shifts & & $101/192$ & $47/192$ \\
In-family control & & $1/512$ & $1/512$ \\
\bottomrule
\end{tabular*}
\end{table}

Greedy DDA returns a controller on 101 of the 192 unlisted trials. All 101 returns fail the
five-point tolerance. The filter prevents 54 wrong returns, 53 of them on the eight-step delay
(Table~\ref{tab:robot-robust}). It leaves 34 errors on the intermediate shift, where the best
controller succeeds 77.9\% of the time. On the original eight shifts, it removes six acceptable
choices, reducing the count from 423 to 417, and leaves the one wrong return in place.

\lead{Limitations}
These experiments use one simulated task, a fixed library, fresh resets, and access to
state and reward features. Point estimates of controller success can misclassify a decision
near the tolerance boundary. A shift missing from the family can invalidate a certificate even
when the fitted likelihoods strongly favor a known candidate. Extending the stopping rule to
account for uncertainty in loss estimates and validating probes on physical systems remain
open problems.

\FloatBarrier
\section{Conclusion}
\label{sec:conclusion}

The evidence a learner needs after transfer depends on which environments would make its
proposed decision unacceptable. This perspective gives a lower bound that handles overlapping
sets of correct answers and a stopping rule that can leave several environments unresolved.
In PickCube, every no-delay trial illustrates the benefit. A single probe leaves two plausible
shifts and an acceptable controller for both.

The choice of probe still matters. Greedy DDA used the fewest online steps, but the tuned
sequence made more acceptable decisions. Their identical counts at 70\% task success explain
why a deployment study should report both relative and absolute performance. Calibration
costs and the errors on unlisted shifts further limit where the method is useful. Repeated deployments can spread the cost of calibration across many decisions, provided
the library covers the shifts the robot encounters.

\lead{Reproducibility}
The supplement gives the proofs, probe laws, model fitting procedure, data splits, stopping
rules, and interaction counts. It separates live trials, replay on stored trajectories, and exact
expectations under a fitted model.

\lead{Ethics}
The experiments use simulated robots and involve no human participants or personal data.
Physical deployment would require task-specific validation of the probes and controllers.

\lead{Use of generative AI}
Generative AI tools assisted with writing and portions of the research code. The authors
reviewed the AI-assisted research code and take responsibility for the manuscript and code.

\clearpage

\pdfbookmark[1]{References}{ddirefs}
{\small\fontsize{8.6}{10.0}\selectfont

\input{references_generated.tex}
}

\clearpage
\appendix
\setcounter{section}{0}
\setcounter{subsection}{0}
\setcounter{table}{0}
\setcounter{figure}{0}
\setcounter{equation}{0}
\renewcommand{\thesection}{S\arabic{section}}
\renewcommand{\thetable}{S\arabic{table}}
\renewcommand{\thefigure}{S\arabic{figure}}
\renewcommand{\theequation}{S\arabic{equation}}
\renewcommand{\theHsection}{supp.\arabic{section}}
\renewcommand{\theHsubsection}{supp.\arabic{section}.\arabic{subsection}}
\renewcommand{\theHtable}{supp.\arabic{table}}
\renewcommand{\theHfigure}{supp.\arabic{figure}}
\renewcommand{\theHequation}{supp.\arabic{equation}}

\pdfbookmark[1]{Supplementary Material}{ddisupp}
\section*{Supplementary Material}
\input{supplement}
\end{document}

%% file: figures/rollouts.tex
\newcommand{\ddiframe}[1]{\raisebox{\dimexpr\depth-.47\totalheight\relax}{\reflectbox{\rotatebox{180}{\includegraphics[height=.117\textwidth]{figures/frame-#1.png}}}}}
\newcommand{\ddidesc}[2]{\parbox[c]{.26\textwidth}{\raggedright\textbf{#1}\par\vspace{1pt}#2}}
\small
\setlength{\tabcolsep}{3pt}
\begin{tabular}{@{}l*{5}{c}@{}}
\toprule
Condition and mean success & Step 0 & Step 12 & Step 24 & Step 37 & Step 49\\
\midrule
\ddidesc{(a) Scale 0.75}{Source policy, 93.9\%} &
\ddiframe{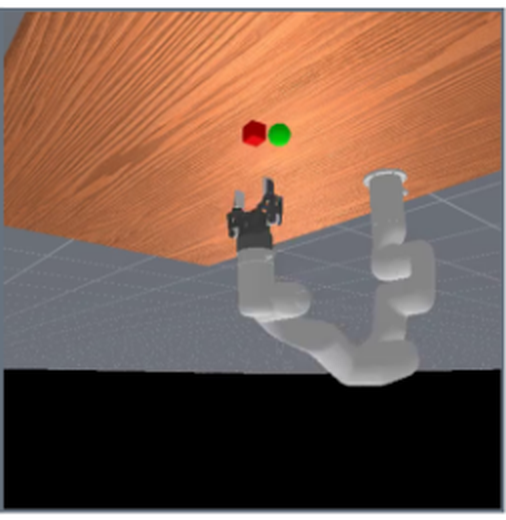} & \ddiframe{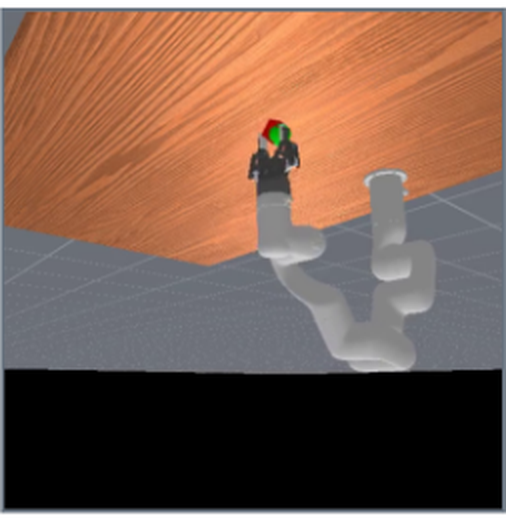} & \ddiframe{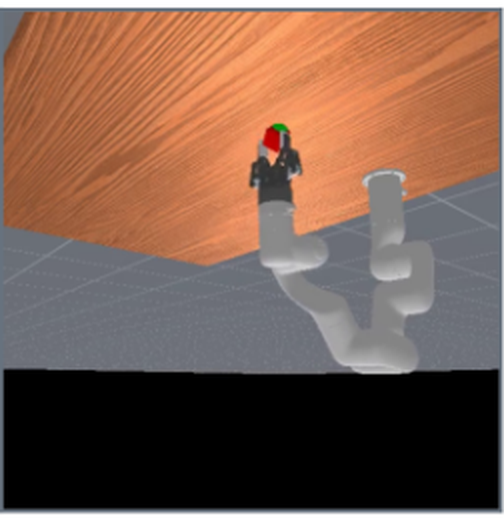} & \ddiframe{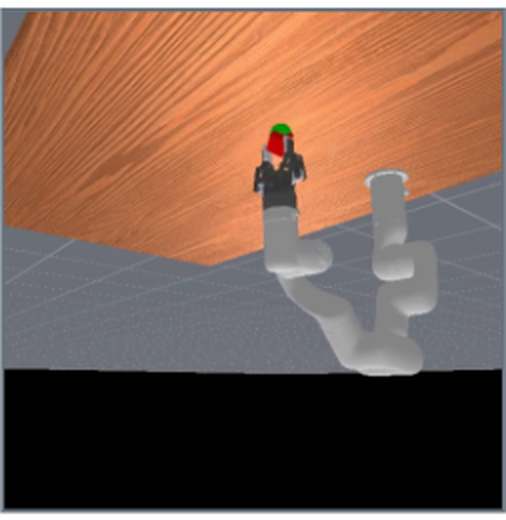} & \ddiframe{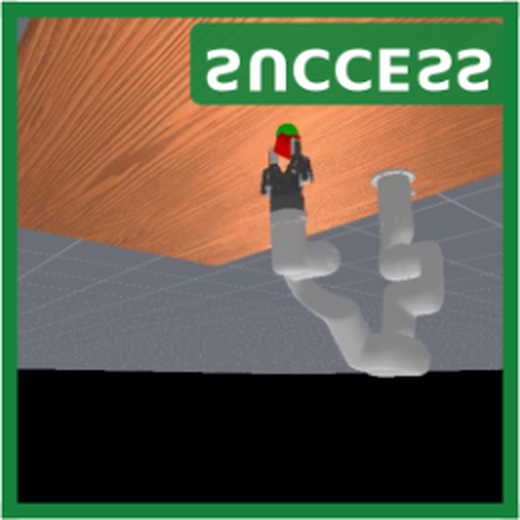}\\\addlinespace[3pt]
\ddidesc{(b) Four-step delay}{Feed-forward policy trained from scratch, 1.6\%} &
\ddiframe{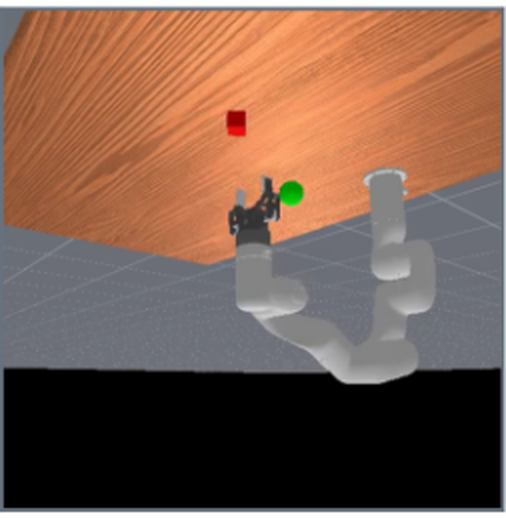} & \ddiframe{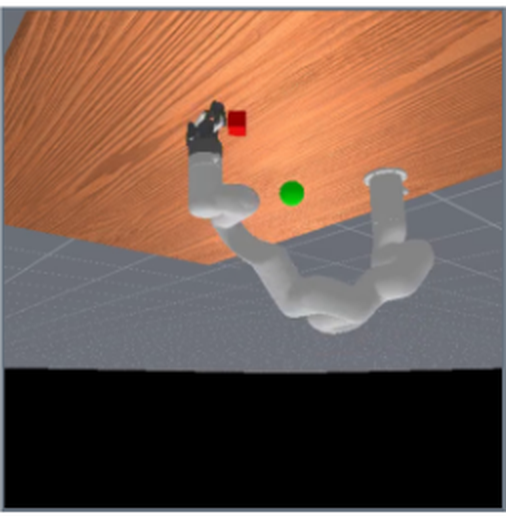} & \ddiframe{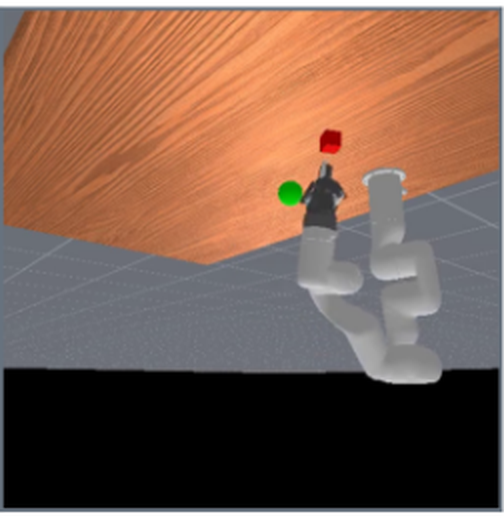} & \ddiframe{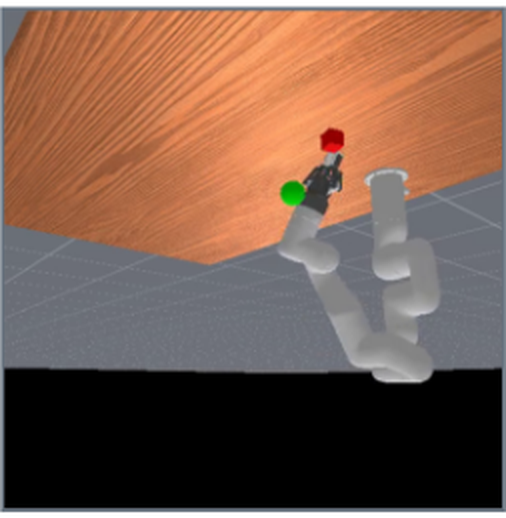} & \ddiframe{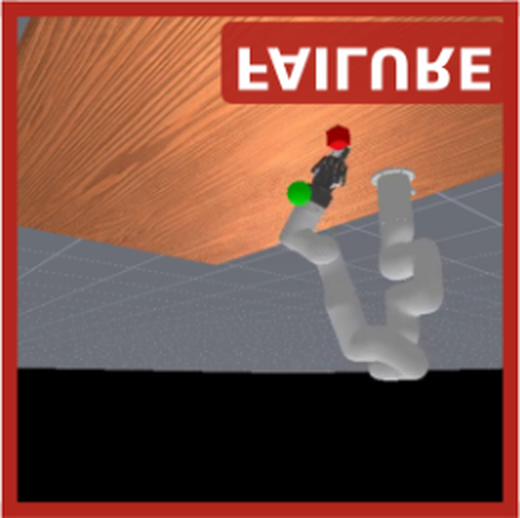}\\\addlinespace[3pt]
\ddidesc{(c) Four-step delay}{History-4 policy trained from scratch, 52.7\%} &
\ddiframe{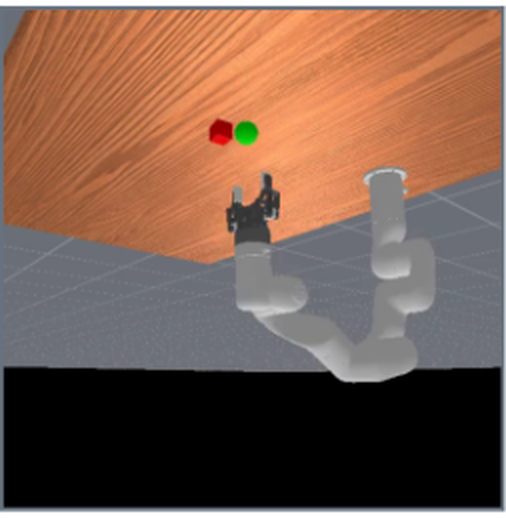} & \ddiframe{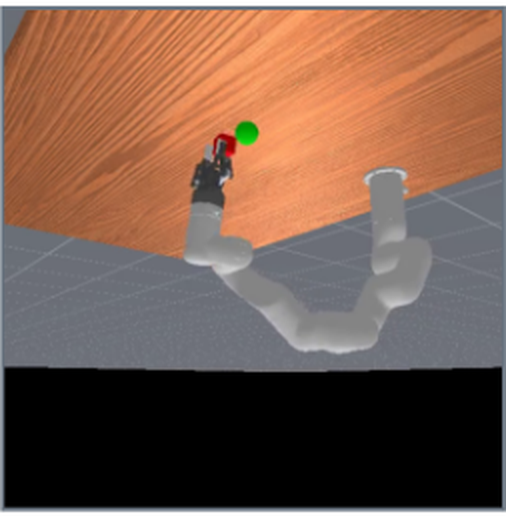} & \ddiframe{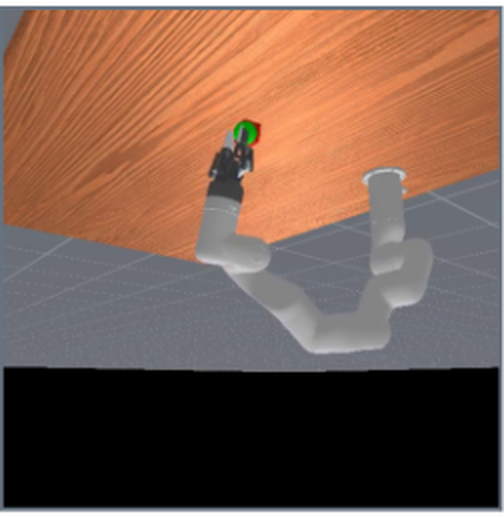} & \ddiframe{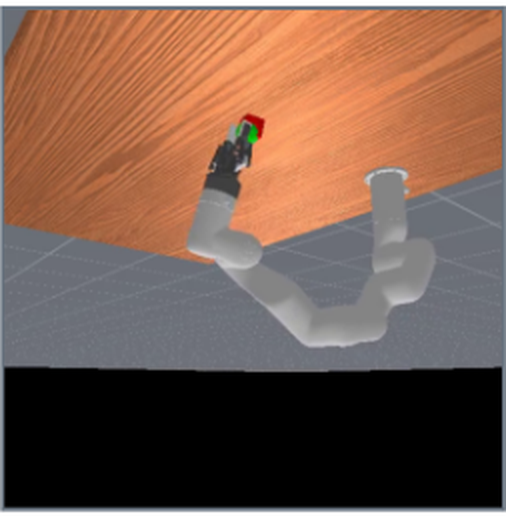} & \ddiframe{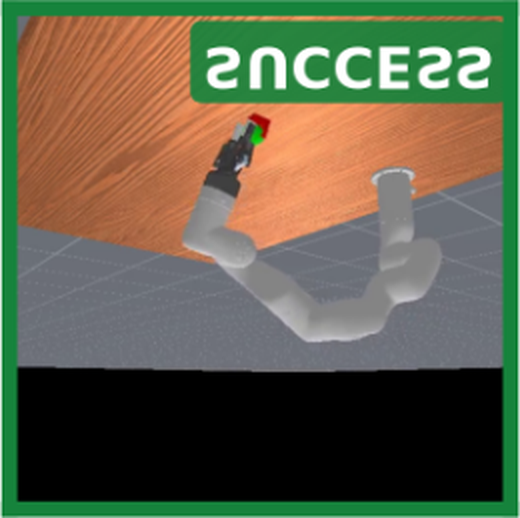}\\\addlinespace[3pt]
\ddidesc{(d) Combined shift}{Fine-tuned policy, 73.0\%} &
\ddiframe{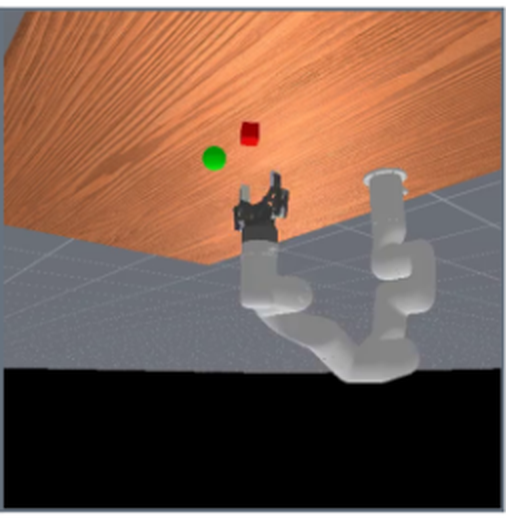} & \ddiframe{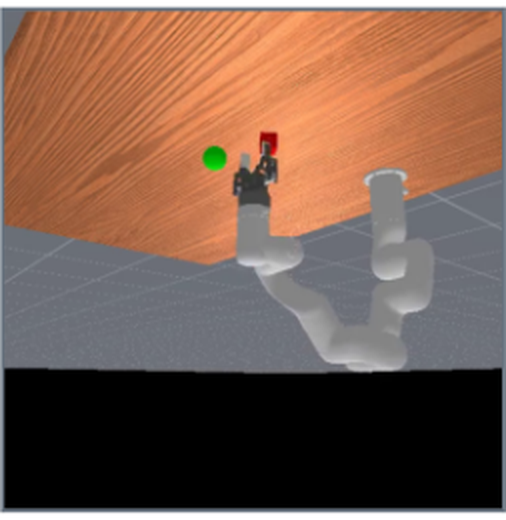} & \ddiframe{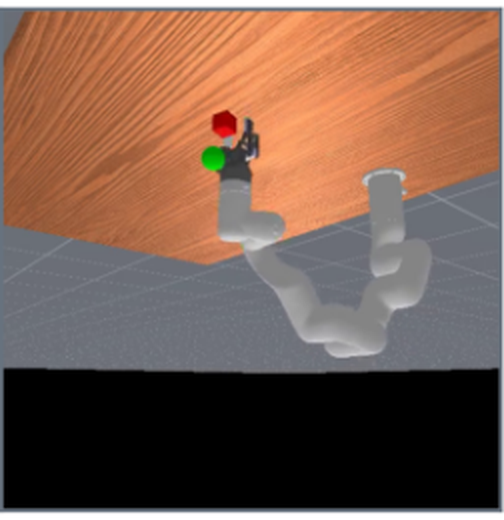} & \ddiframe{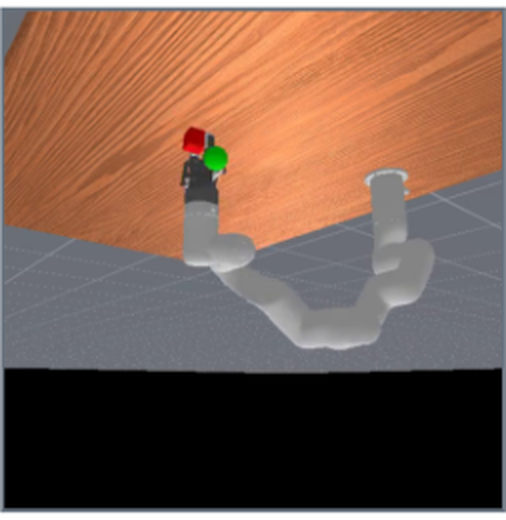} & \ddiframe{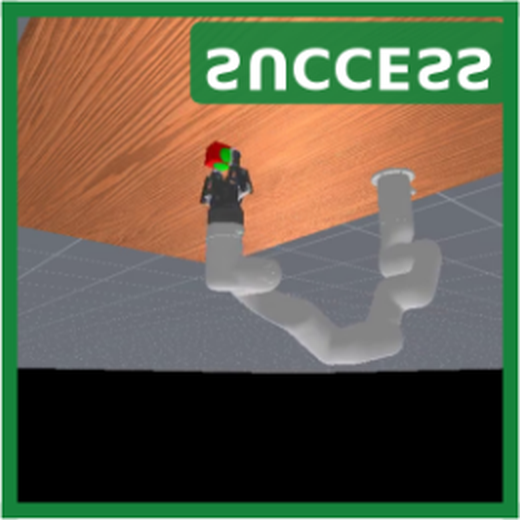}\\
\bottomrule
\end{tabular}

%% file: supplement.tex
\setlength{\parskip}{.75em}
\titlespacing*{\section}{0pt}{2ex plus .5ex minus .2ex}{1.25ex}
\titlespacing*{\subsection}{0pt}{1.8ex plus .5ex minus .2ex}{.85ex}
\section{Proofs and zero-probe decisions}
\label{app:proofs}

\subsection{Proof of Proposition~\ref{prop:lower}}
\label{app:lower}

Fix a target $\theta$ and condition on the source information. Write $q_\vartheta(d)$ for
$\Pr_\vartheta\{\hat d=d\}$ and $N_a(\tau)$ for the number of times the learner uses probe
$a$ before stopping. The acceptable outputs have total mass at least $1-\delta$, so some
$d\in\Dgood(\theta)$ has $q_\theta(d)\geq(1-\delta)/m_\theta$. For every
$\theta'\in\Alt(d;z)$, correctness on $\theta'$ implies $q_{\theta'}(d)\leq\delta$.

Suppose $\mathbb E_\theta[\tau]<\infty$. In the likelihood ratio of stopped transcripts,
the learner's conditional rules for choosing probes, stopping, and selecting an output cancel.
The expected log-likelihood ratio for a use of $a$, conditional on the preceding history and
the chosen probe, is $\KL(P_\theta^a\Vert P_{\theta'}^a)$. The finite probe set, finite
divergences, and finite expected stopping time justify summing the conditional expectations.
Applying binary data processing to the event $\{\hat d=d\}$ gives
\begin{equation}
 \sum_a\mathbb E_\theta[N_a(\tau)]\,\KL(P_\theta^a\Vert P_{\theta'}^a)
 \ \geq\ \kl(q_\theta(d),q_{\theta'}(d))
 \ \geq\ \kl\big((1-\delta)/m_\theta,\delta\big).
 \label{eq:measure}
\end{equation}
For $p,q\in(0,1)$, $\kl(p,q)=p\log(p/q)+(1-p)\log((1-p)/(1-q))$, with the usual
boundary conventions. When $p>q$, this quantity increases in $p$ and decreases in $q$.
The condition on $\delta$ ensures $(1-\delta)/m_\theta>\delta$, which gives the second
inequality and makes the right-hand side positive.

For finite radius the alternative set is nonempty. Equation~\eqref{eq:measure} therefore
rules out $\mathbb E_\theta[\tau]=0$. Set $w(a)=\mathbb E_\theta[N_a(\tau)]/
\mathbb E_\theta[\tau]$. These weights sum to one. Taking the infimum over the alternatives
for the selected $d$ gives
\[
 \kl\big((1-\delta)/m_\theta,\delta\big)
 \ \leq\ \mathbb E_\theta[\tau]\!
 \inf_{\theta'\in\Alt(d;z)}\sum_a w(a)\KL(P_\theta^a\Vert P_{\theta'}^a)
 \ \leq\ \mathbb E_\theta[\tau]\,\Info(\theta\mid z).
\]
A positive finite radius gives the stated bound. A zero radius contradicts finiteness of
the expected stopping time. If two targets have disjoint acceptable sets, one may instead
apply binary data processing to $\{\hat d\in\Dgood(\theta)\}$ for that pair. Its probabilities
are at least $1-\delta$ and at most $\delta$, yielding the numerator $\kl(1-\delta,\delta)$.

\subsection{Proof of Corollary~\ref{cor:sufficiency}}

A fixed decision works everywhere precisely when it belongs to every acceptable set.
For $\Theta_{z_1}\subseteq\Theta_{z_2}$, each decision has
$\Alt(d;z_1)\subseteq\Alt(d;z_2)$. Restricting the infimum in Eq.~\eqref{eq:radius} cannot
decrease the rate for any allocation. Optimizing over the same allocations and decisions
preserves the inequality. Taking reciprocals reverses it, as claimed.

\subsection{Randomized decisions without probes}

Without observations the output distribution $q$ must be the same under every compatible
target. Thus a randomized zero-probe rule exists with the required guarantee exactly when
some $q\in\Delta(\mathcal D)$ satisfies
\[
 \min_{\theta\in\Theta_z}\sum_{d\in\Dgood(\theta)}q(d)\geq 1-\delta.
\]
For the sets $\{a,b\}$, $\{b,c\}$, and $\{a,c\}$, each decision contributes to two sets.
Their average probability is at most $2/3$, and uniform randomization attains that bound
on each target. For $\{a,b\}$, $\{a\}$, and $\{b\}$, the first target overlaps both others,
yet $\min\{q(a),q(b)\}\leq 1/2$. Each proposed output still has a distinct alternative.

\clearpage
\subsection{Simultaneous coverage and the stopping guarantee}
\label{app:coverage}

Fix the true target $\theta$ and any other candidate $\theta'$. Under mutually absolutely
continuous probe laws, $M_t=\exp(\ell_t(\theta')-\ell_t(\theta))$ is a nonnegative martingale
under $\theta$ with $M_0=1$. Conditional on the history and chosen action, the next likelihood
ratio has mean one. Adaptive probe selection preserves this property because the learner
chooses the probe before observing its outcome. Ville's inequality gives
$\Pr_\theta\{\sup_t M_t\geq e^\beta\}\leq e^{-\beta}$. The same inequality holds for a
nonnegative supermartingale when the ratio has conditional mean at most one.

Exclusion of $\theta$ at any round implies that some other candidate has crossed the
likelihood threshold. A union bound over all $K-1$ competitors gives
\begin{equation}
 \Pr_\theta\{\exists t:\theta\notin\Cset_t\}
 \leq (K-1)e^{-\beta}=\delta,
 \qquad \beta=\log\big((K-1)/\delta\big).
 \label{eq:coverage}
\end{equation}
On the complementary event, $G(\Cset_t)\subseteq\Dgood(\theta)$ at every round. Hence
the probability of returning an unacceptable decision is at most $\delta$, regardless of the
probe selector. No conclusion about the probability of abstaining follows. When $K=1$,
the unique candidate already determines a nonempty acceptable set. For fitted likelihoods
and losses, both coverage and acceptability require empirical assessment.

\section{Probe selection in the controlled problems}
\label{app:algorithm}

All controlled selectors use $\beta_t=\log(2|\Theta|(t+1)^2/\delta)$. For a pair of
plausible targets $i,j$ and probe $a$, define the symmetric separation
\[
 J_a(i,j)=\tfrac12\big[\KL(P_i^a\Vert P_j^a)+\KL(P_j^a\Vert P_i^a)\big].
\]
Pairwise DDA maximizes the minimum $J_a(i,j)$ over unordered pairs satisfying
$\Dgood(i)\cap\Dgood(j)=\varnothing$. System identification uses the minimum over
all plausible pairs. Total information takes the weighted average over all plausible pairs,
with weights proportional to $\pi_t(i)\pi_t(j)$. When the pair set is empty the separation
scores are zero. Ties are broken at random. Uniform random samples a probe uniformly,
and round robin chooses a least-used probe.

For a nonempty common set, the controlled implementation minimizes posterior expected
loss over that set. If the cap is reached without a common decision, it scores a fallback
choice that minimizes posterior expected loss over the entire decision set. This distinction
matters for the chance-level result in Table~\ref{tab:counterexamples}. The PickCube
implementation records an unresolved trial in that situation and returns no controller.

\section{Controlled models and source information}
\label{app:experiments}

\subsection{Binary decision with a nuisance variable}

The target is $(b,n)\in\{0,1\}\times\{0,\ldots,7\}$. Correctly predicting $b$ incurs zero
loss and the other decision incurs unit loss. The probabilities of a positive Bernoulli outcome
for the three probes are
\[
 p_{\rm nuisance}=0.05+0.90n/7,\quad
 p_{\rm decision}=0.25+0.50b+0.04(n/7-0.5),\quad
 p_{\rm mixed}=0.15+0.45b+0.30n/7.
\]
We clip probabilities to $[0.01,0.99]$ and use $\epsilon=0$, $\delta=0.05$, and a cap
of 250 probes.

\subsection{Scalar linear control}

The target is $(A,n)$ with $A\in\{0.65,0.90,1.10\}$ and
$n\in\{-0.90,-0.30,0.30,0.90\}$. The state follows $x_{t+1}=Ax_t+u_t+\xi_t$, with
control $u_t=-kx_t$ and process noise $\xi_t$. The three decisions are the optimal
infinite-horizon linear quadratic regulator gains for the three possible values of $A$, with
state weight $Q=1$ and action weight $R=0.1$. For a stable gain, the cost factor is
$J_A(k)=(1+0.1k^2)/(1-(A-k)^2)$. Loss is $(J_A(k)-J_A^\star)/J_A^\star$, where
$J_A^\star$ is the minimum over the three gains. The Gaussian probes have means $A$, $n$,
and $0.65A+0.35n$, with respective variances $0.015$, $0.003$, and $0.025$.
We use $\epsilon=0.01$, $\delta=0.05$, and a cap of 250 probes.

\subsection{Initial scores and trial counts}

The unrestricted condition gives all candidates equal initial scores. Known coordinates
exclude incompatible candidates. For the noisy nuisance condition, a candidate with nuisance
index $j$ receives initial log score $-8(j-j_\star)^2$, where $j_\star$ is the true nuisance
index. The score favors nearby indices while leaving each one finite.
Table~\ref{tab:controlled-full} reports mean probe counts under these conditions.

\begin{table}[!htbp]
\centering
\caption{Mean probes per trial by source condition. Knowing the decision coordinate fixes the
correct label in the finite problem and the optimal gain in linear control. The nuisance
coordinate does neither.}
\label{tab:controlled-full}
\small
\setlength{\tabcolsep}{3pt}
\begin{tabular*}{.99\linewidth}{@{\extracolsep{\fill}}llrrrrr@{}}
\toprule
Problem & Source condition & Pairwise DDA & Total info. & System ID & Random & Round robin\\
\midrule
Finite & none & 26.62 & 240.29 & 79.42 & 45.17 & 45.31\\
Finite & nuisance known & 24.11 & 24.11 & 24.11 & 42.12 & 42.74\\
Finite & noisy nuisance & 24.11 & 181.05 & 29.03 & 42.15 & 42.74\\
Finite & decision known & 0 & 0 & 0 & 0 & 0\\
\addlinespace[3pt]
Linear & none & 8.20 & 9.36 & 40.66 & 22.33 & 20.93\\
Linear & nuisance known & 8.20 & 8.20 & 8.20 & 22.30 & 20.93\\
Linear & noisy nuisance & 8.20 & 9.34 & 16.79 & 22.30 & 20.93\\
Linear & decision known & 0 & 0 & 0 & 0 & 0\\
\bottomrule
\end{tabular*}
\end{table}

\lead{Trial counts}
The main design uses 20 seeds and 50 repetitions for each of 16 finite and 12 linear targets.
The stored aggregates for DDA, random, system identification, and total information in the
unrestricted, known-nuisance, and known-decision conditions contain 16,032 and 12,024 records,
respectively. The excess counts match two short checks per target with seed 0 and a 30-probe cap. The other cells in Table~\ref{tab:controlled-full} contain 16,000 and 12,000
records. Tables~\ref{tab:controlled-main} and~\ref{tab:controlled-full} report the pooled means.

As a sensitivity check, subtracting the probe counts from a replay of the short checks leaves
26.63 versus 45.20 probes for DDA and random in the finite problem and 8.20 versus 22.33
in linear control. The relative savings still round to 41\% and 63\%.

\subsection{Distance and representation constructions}

\lead{Distance}
The source lies at the origin. The two possible candidate sets are
$\{(-0.05,0),(0.05,0)\}$ or $\{(1,-10),(1,10)\}$. The sign of the first coordinate determines
the decision. Three Gaussian probes observe the first coordinate, the second coordinate, or
their average, with variances $0.05$, $0.05$, and $0.10$. The distant pair shares a decision
at distance $\sqrt{101}\simeq 10.05$. The nearby pair requires evidence about the sign.
The main design uses 100 repetitions per target and seed, with a 500-probe cap.

\lead{Representation}
A binary decision and a binary nuisance give four targets. Two Gaussian probes with variance
$0.05$ have means equal to the respective labels. The first probe separates opposite decisions
at rate $1/(2\times 0.05)=10$ nats, giving reciprocal rate $0.1$. Setting its mean to zero for
all targets removes this distinction. The second probe still reveals the nuisance, and the
decision radius is zero. Every method exhausts the 100-probe budget in the full runs.
Both constructions use $\epsilon=0$ and $\delta=0.05$.

The DDA aggregates contain 4,004 records per distance condition and 4,008 per representation
condition, matching 4,000 full trials plus four and eight short checks, respectively. Table~\ref{tab:counterexamples} gives the full-run cap
of 100 for the collapsed representation. Including the shorter checks gives a mean of
$(4{,}000\times100+8\times20)/4{,}008=99.84$ probes and the same 50\% correctness.

\clearpage
\section{Robot interfaces and policy training}
\label{app:robot}

\subsection{State, action history, and checkpoint checks}

The 74-dimensional feed-forward observation combines task geometry, end-effector state,
and robot-state features padded to a fixed width. The History-4 configuration adds three
earlier seven-dimensional actions and three validity indicators, giving 98 inputs. To migrate
a checkpoint we copy the original 74 input columns and set the 24 new columns to zero.
Across 257 test inputs, the actor and value predictions agree exactly with the original,
within the required error of $10^{-7}$.

The XArm Robotiq gripper accepts native commands in $[0,0.81]$. A canonical command
$g\in[-1,1]$ maps to $0.405(1-g)$. Before training and evaluation, we checked the Cartesian
signs, common action bounds, and consistency of action histories. We also verified that partial
resets clear the delay queue only for terminated environments and that resuming training
preserves a best checkpoint from update zero.

\subsection{Training and checkpoint selection}

The earlier policy study compares the pretrained controller before target training (update 0),
training from scratch, and PPO fine-tuning~\citep{schulman2017}. Each feed-forward condition
has two source policies, three scratch runs, and six source and adaptation seed combinations
for fine-tuning. The latency conditions also include four-action histories. PPO runs 244 updates,
each with 2,048 parallel environments and 20 rollout steps, giving 40,960 interactions per update.
The standard learning rate is $3\times10^{-4}$. We validate at update 0 and every five updates,
select by validation success with return as a tie-breaker, and evaluate each selected policy
on 1,024 fresh episodes. Evaluating a source policy at update 0 still consumes target data.

\begin{table}[!htbp]
\centering
\caption{Mean held-out PickCube success across policies. Each policy has 1,024 evaluation episodes.
Bold marks the highest mean within each row. Update 0 precedes any target training.
The latency rows in the second panel use the four most recent actions.}
\label{tab:robot-main}
\small
\setlength{\tabcolsep}{4.2pt}
\begin{tabular*}{.82\linewidth}{@{\extracolsep{\fill}}lrrr@{}}
\toprule
\multicolumn{4}{@{}l}{\textit{A. Feed-forward policies}}\\
\addlinespace[2pt]
Shift & Update 0 & Scratch & Fine-tune\\
\midrule
Action scale $0.75$ & .939 & \textbf{1.000} & .999\\
Observation noise & .870 & \textbf{.980} & .960\\
Observation dropout & .631 & \textbf{.962} & .910\\
Latency 2 & .112 & .665 & \textbf{.818}\\
Combined hard & .125 & .215 & \textbf{.730}\\
Randomized interface & .135 & .099 & \textbf{.158}\\
Latency 4 & .013 & .016 & \textbf{.034}\\
\midrule
\multicolumn{4}{@{}l}{\textit{B. Policies with four recent actions}}\\
\addlinespace[2pt]
Shift & Update 0 & History-4 scratch & History-4 fine-tune\\
\midrule
Latency 2 & .114 & .894 & \textbf{.928}\\
Latency 4 & .015 & \textbf{.527} & .269\\
\bottomrule
\end{tabular*}
\end{table}

Under four-step delay, the mean for scratch training rises from $0.016$ to $0.527$ with
action history. The interval for the latter spans $[0,1]$. On the combined shift, the policy-level
intervals are $[0.428,1]$ for fine-tuning and $[0,1]$ for scratch training. More evaluation
episodes reduce uncertainty for a given policy, but the number of trained policies limits
inference about the training procedure~\citep{agarwal2021}.

\clearpage
\subsection{Learning-rate sensitivity}

On two shifts we repeat fine-tuning at $3\times10^{-5}$ using the same six source and
adaptation seed pairs as at the standard rate. Mean held-out success decreases on both shifts
(Table~\ref{tab:lr}). With only six pairs and multiple comparisons, the tests are exploratory.
A tenfold reduction in step size does not resolve the observed transfer failures.

\begin{table}[!htbp]
\centering
\caption{Fine-tuning at two learning rates. The difference is the mean paired change from the
standard to the lower rate, calculated before rounding. Exact two-sided paired sign-flip
$p$ values are unadjusted for multiple comparisons.}
\label{tab:lr}
\small
\setlength{\tabcolsep}{4.2pt}
\begin{tabular*}{.85\linewidth}{@{\extracolsep{\fill}}lrrrr@{}}
\toprule
Shift & Standard LR & Low LR & Difference & $p$ value\\
\midrule
Observation dropout & \textbf{.910} & .848 & $-.061$ & .0312\\
Randomized interface & \textbf{.158} & .136 & $-.022$ & .8438\\
\bottomrule
\end{tabular*}
\end{table}

\section{Aggregation and uncertainty}
\label{app:audit}

All 204 scheduled held-out evaluations completed. They comprise 126 feed-forward jobs,
24 lower-rate jobs, 36 History-4 jobs, 14 feed-forward source evaluations, and four History-4
source evaluations. At 1,024 episodes per job the total is 208,896 episodes. The aggregation
contains 49 policy summaries and 190 distinct checkpoint hashes.

Policy seeds are the unit of inference for training comparisons. We use Student-$t$ intervals
when at least three policies are present and exact sign-flip tests for matched comparisons.
Episode-level Wilson intervals describe evaluation noise for a fixed controller. They do not
capture variation across training runs. The probe comparisons below condition on the fixed
library and the calibration data. Their trial counts describe performance on the specified
shifts and reset batches.

\FloatBarrier
\section{Seven-shift replay}
\label{app:stage-e}

\subsection{Library construction and shifts}

For each of the seven shifts we retain the XArm scratch checkpoint with the highest evaluated
success on that shift in the earlier policy study. Five shifts have three candidate runs and
each of the two latency shifts has six, including History-4 variants. We freeze this shortlist
before collecting calibration and replay data. A single pretrained Panda controller evaluated
with two history lengths completes the nine-configuration library.

The individual shifts use command scale $0.75$, delay of two or four steps, observation dropout
$0.10$, or Gaussian observation noise with standard deviation $0.01$. The combined condition
uses scale $0.80$, delay 2, noise standard deviation $0.01$, payload mass multiplier $1.25$, and
friction multiplier $0.70$. The randomized interface varies scale over $[0.70,1.30]$, integer
delay from 0 to 4, noise standard deviation over $[0,0.02]$, and dropout over $[0,0.15]$.
Table~\ref{tab:robot-decision-matrix} gives the calibration success estimates.

\begin{table}[!htbp]
\centering
\caption{Calibration success over 512 episodes per cell. Bold entries are within 0.05 of the row
maximum. The seven XArm columns correspond to action scale (A), combined shift (C),
randomized interface (R), two- and four-step delay (L2, L4), dropout (D), and noise (N).
S1 and S4 denote the Panda controller with one and four recent actions.}
\label{tab:robot-decision-matrix}
\small
\setlength{\tabcolsep}{2.4pt}
\begin{tabular*}{.99\linewidth}{@{\extracolsep{\fill}}lrrrrrrrrr@{}}
\toprule
Target & A & C & R & L2 & L4 & D & N & S1 & S4 \\
\midrule
Action scale $0.75$ & \textbf{1.000} & 0.029 & 0.008 & 0.070 & 0.057 & \textbf{0.980} & \textbf{0.965} & \textbf{0.967} & \textbf{0.967} \\
Combined hard & 0.232 & \textbf{0.561} & 0.252 & \textbf{0.559} & 0.373 & 0.420 & 0.297 & 0.164 & 0.170 \\
Randomized interface & 0.076 & 0.113 & 0.229 & \textbf{0.348} & 0.271 & \textbf{0.328} & 0.191 & 0.242 & 0.295 \\
Latency 2 & 0.146 & 0.508 & 0.443 & \textbf{0.996} & 0.654 & 0.336 & 0.184 & 0.131 & 0.127 \\
Latency 4 & 0.016 & 0.193 & 0.287 & 0.742 & \textbf{0.807} & 0.059 & 0.012 & 0.023 & 0.027 \\
Observation dropout & 0.670 & 0.021 & 0.064 & 0.133 & 0.201 & \textbf{0.967} & 0.814 & 0.660 & 0.756 \\
Observation noise & 0.898 & 0.047 & 0.143 & 0.238 & 0.256 & \textbf{0.994} & \textbf{0.984} & 0.906 & 0.906 \\
\bottomrule
\end{tabular*}
\end{table}

\subsection{From a trajectory to a categorical observation}

A probe starts from a reset and runs one controller for 12 steps. Each step contributes
the reward, seven normalized commands, root-mean-square and mean absolute changes in
observations, and the fraction of zero coordinates. These features require access to simulator
state and rewards.

For each shift and probe, we split 512 diagnostic episodes by reset batch. We fit an Extra Trees
classifier on 256 episodes per shift, estimate label frequencies on 128, and reserve 128 for
internal validation. Each probe has its own classifier with 96 randomized trees and at least
four samples per leaf. Internal classification accuracy ranges from 0.906 to 0.962. If label $y$
appears $n_{\theta,a,y}$ times in the likelihood split, the fixed likelihood for a $K$-class
model is
\begin{equation}
 \widehat p_\theta(y\mid a)=\frac{n_{\theta,a,y}+0.5}{128+0.5K}.
 \label{eq:smoothing}
\end{equation}
The replay uses $K=7$. We freeze the classifiers and likelihoods before testing.

\subsection{Probe selectors and controller choice}
\label{app:selectors}

Greedy DDA uses Eq.~\eqref{eq:dda}. For a tie in the predicted probability of a certificate,
it maximizes
\begin{equation}
 T_t(a)=\sum_y\max_{d\in\mathcal D}
 \sum_{\theta:\,d\in\Dgood(\theta)}\pi_t(\theta)p_\theta(y\mid a).
 \label{eq:tie}
\end{equation}
The inner sum is the joint probability of outcome $y$ and acceptability of $d$. Maximizing
separately for each outcome lets the hypothetical output depend on the observation.
When several controllers pass the actual common-decision test, all selectors return the one
with the highest worst-case calibration success across the plausible targets.

Full identification maximizes $\sum_y\max_\theta\pi_t(\theta)p_\theta(y\mid a)$.
Information gain maximizes the expected decrease in target entropy. Uniform random draws
from the nine probes, and round robin follows the column order in
Table~\ref{tab:robot-decision-matrix}. For the fixed replay comparator we use the calibration
probe giving the highest frequency of an acceptable return after one probe, breaking ties
by worst-target retention. This selects the observation-noise controller. All methods stop
on the same common-decision criterion, even those whose probe scores target identification.

\subsection{Replay protocol and outcomes}

Each shift--probe combination has 1,024 held-out rollouts. For every combination, 50 trials
receive disjoint sequences of 18 records each. Selectors share the sequences and consume the
next unused record for each requested probe. The cap is 18 probes and the cutoff is
$\beta=\log(6/0.05)\simeq4.787$. We score each selected controller on 1,024 independent
deployment episodes per target and controller.

\begin{table}[!htbp]
\centering
\caption{Seven-shift replay with 350 trials per selector and 12 steps per probe. Every trial
returned a controller before the cap. Mean success averages the held-out success probability
of the selected policies. Acceptability uses the five-point tolerance.}
\label{tab:robot-probing}
\small
\setlength{\tabcolsep}{4.2pt}
\begin{tabular*}{.96\linewidth}{@{\extracolsep{\fill}}lrrrr@{}}
\toprule
Probe selector & Mean steps & One probe (\%) & Acceptable (\%) & Mean success \\
\midrule
DDA & 12.00 & 100.0 & 85.7 & 0.815 \\
Uniform random & 14.57 & 81.1 & 80.9 & 0.820 \\
Round robin & 12.00 & 100.0 & 85.7 & 0.820 \\
Information gain & 12.00 & 100.0 & 85.7 & 0.820 \\
Full identification & 12.00 & 100.0 & 85.7 & 0.820 \\
Fixed calibration probe & 12.00 & 100.0 & 85.7 & 0.815 \\
\bottomrule
\end{tabular*}
\end{table}

All 50 DDA choices on the randomized interface fall outside the held-out tolerance.
The true target stays plausible in 35 of these trials, compared with 36 for round robin.
In those 35 DDA trials the selected dropout policy scores $0.328$ in calibration against
a maximum of $0.348$. On held-out episodes the corresponding values are $0.412$ and
$0.513$. Thus a target can remain in the plausible set while its estimated acceptable set
changes between calibration and evaluation.

\subsection{Fitted radii and unlisted shifts}
\label{app:rates}

For each acceptable output $d$ at $\theta$ we solve a finite linear program in $w$ and $r$,
\begin{equation}
 \max_{w\in\Delta(\mathcal A),\,r\in\mathbb R}\ r
 \quad\text{subject to}\quad
 \sum_a w(a)\KL(\widehat P_\theta^a\Vert\widehat P_{\theta'}^a)\geq r
 \quad\text{for every }\theta'\in\Alt(d;z).
 \label{eq:lp}
\end{equation}
We take the largest optimum over $d$ using the calibration acceptable sets. For full
identification we constrain the rate against every other target. The largest difference in
Table~\ref{tab:robot-radius} occurs under observation dropout, where the same controller
works under several shifts. The estimated rates depend on the chosen features, classifier,
and smoothing.

\begin{table}[!htbp]
\centering
\caption{Seven-shift information radii in nats per 12-step probe under the fitted model.
The two rightmost columns give mean probe counts on held-out replay trials.}
\label{tab:robot-radius}
\small
\setlength{\tabcolsep}{4.2pt}
\begin{tabular*}{.91\linewidth}{@{\extracolsep{\fill}}lrrrr@{}}
\toprule
Target & Decision radius & Full-ID radius & DDA probes & Random probes \\
\midrule
Action scale $0.75$ & 5.364 & 5.322 & 1.00 & 1.36 \\
Combined hard & 5.393 & 5.390 & 1.00 & 1.00 \\
Randomized interface & 5.209 & 3.372 & 1.00 & 1.36 \\
Latency 2 & 5.393 & 5.390 & 1.00 & 1.32 \\
Latency 4 & 5.391 & 5.391 & 1.00 & 1.22 \\
Observation dropout & 5.394 & 2.332 & 1.00 & 1.04 \\
Observation noise & 5.401 & 4.694 & 1.00 & 1.20 \\
\bottomrule
\end{tabular*}
\end{table}

Nominal dynamics and scale $1.25$ are outside this seven-target model. On each extra shift,
all six selectors return an acceptable controller in all 50 trials. DDA always uses one probe.
The likelihood model has no unknown-target category. These two shifts happen to admit the
choices it makes, whereas the three shifts in Section~\ref{sec:unseen} expose errors in the
eight-target model.

\subsection{Interaction counts}

Success calibration uses $63\times512\times50=1{,}612{,}800$ steps, and probe calibration
uses $63\times512\times12=387{,}072$. The two unlisted shifts account for an additional
571,392 calibration steps excluded from fitting. Across all nine shifts the held-out probe
and policy banks use 5,142,528 steps. Replay consumes stored rollouts. We charge each method
12 steps per record it requests.

\FloatBarrier
\clearpage
\section{Live compound shifts, planning, and robustness}
\label{app:compound}

\subsection{Calibration and live sampling}

The compound study reuses the nine controllers from Section~\ref{app:stage-e}. For each of
the 72 shift--controller pairs, the success table uses 256 episodes of 50 steps. Each of the
72 shift--probe pairs receives 512 diagnostic episodes of 12 steps, with the same features,
classifier, reset-batch split, and smoothing as in Eq.~\eqref{eq:smoothing}, now with $K=8$.
We fix $\beta=\log(7/0.05)\simeq4.942$ and allow three probes.

We assign 64 trial lanes per shift. Each distinct combination of shift, round, and requested
probe triggers one fresh batch of 64 simulator lanes. Selectors requesting that probe on the
same trial and round see the same lane. Each method pays for the probes it requests.
Across seven selectors, 169 batches cost 129,792 steps including unused lanes. A separate
bank of 1,024 episodes per shift and controller costs 3,686,400 steps. We use that bank only
after recording all decisions. Table~\ref{tab:compound-by-target} pairs these held-out outcomes
with the calibration radii from Eq.~\eqref{eq:lp}.

\begin{table}[!htbp]
\centering
\caption{Live results by shift. Each radius is in nats per 12-step probe. Best success is the
maximum held-out success in the library. DDA and Fixed count acceptable returns for greedy
DDA and the tuned sequence, respectively.}
\label{tab:compound-by-target}
\small
\setlength{\tabcolsep}{3pt}
\begin{tabular*}{.98\linewidth}{@{\extracolsep{\fill}}lrrrrr@{}}
\toprule
Shift (scale, dropout, delay) & Decision radius & Full-ID radius &
Best success & DDA & Fixed \\
\midrule
$0.75$, $0$, $0$   & 5.172 & 2.536 & $100.0\%$ & $64/64$ & $64/64$ \\
$0.75$, $0$, $4$   & 3.776 & 3.776 & $76.9\%$  & $60/64$ & $58/64$ \\
$0.75$, $0.10$, $0$ & 5.019 & 1.528 & $96.8\%$ & $64/64$ & $64/64$ \\
$0.75$, $0.10$, $4$ & 1.342 & 1.342 & $36.4\%$ & $0/64$ & $46/64$ \\
$1.00$, $0$, $0$   & 5.194 & 2.448 & $100.0\%$ & $64/64$ & $64/64$ \\
$1.00$, $0$, $4$   & 5.090 & 5.090 & $79.4\%$  & $60/64$ & $62/64$ \\
$1.00$, $0.10$, $0$ & 4.977 & 1.938 & $96.8\%$ & $64/64$ & $64/64$ \\
$1.00$, $0.10$, $4$ & 2.162 & 2.162 & $48.9\%$ & $47/64$ & $34/64$ \\
\bottomrule
\end{tabular*}
\end{table}

\subsection{Fixed sequences and exact planning}
\label{app:planning}

Before live collection, we score fixed sequences by multiplying the empirical probabilities
of their outcome labels from internal validation. At each hypothetical step we update scores
using the frozen likelihoods and apply the common stopping rule. The best first probe uses
the two-step delay controller. The highest-scoring three-probe schedule repeats the dropout
controller. Both schedules can terminate early.

To plan adaptively, let $h$ record the probes and outcomes, $b$ the remaining budget, and
$\pi_h$ the normalized target weights. If the common-decision rule returns $d(h)$, its
terminal value is $\sum_\theta\pi_h(\theta)\ind\{d(h)\in\Dgood(\theta)\}$. Without a
certificate and with $b=0$, the value is zero. Otherwise the recursion is
\begin{equation}
 V(h,b)=\max_{a\in\mathcal A}\sum_y
 \left[\sum_\theta \pi_h(\theta)p_\theta(y\mid a)\right]
 V\big(h\mathbin{\|}(a,y),b-1\big),
 \label{eq:planning}
\end{equation}
where $h\mathbin{\|}(a,y)$ appends one observation. Ties favor fewer expected probes.
We start with uniform weights and enumerate the full three-round tree under the fitted laws.
The best of the $9^3=729$ fixed sequences under that model matches the schedule chosen on
internal validation.

\begin{table}[!htbp]
\centering
\caption{Expected probability of an acceptable certificate and expected probe steps.
Both calculations use the calibration success table. The internal validation frequencies
also served to select the fixed sequence, so that column is a sensitivity check.}
\label{tab:exact-planning}
\small
\setlength{\tabcolsep}{4.2pt}
\begin{tabular*}{.89\linewidth}{@{\extracolsep{\fill}}lrrrr@{}}
\toprule
& \multicolumn{2}{c}{Fitted outcome model} & \multicolumn{2}{c}{Validation frequencies} \\
\cmidrule(lr){2-3}\cmidrule(lr){4-5}
Selector & Acceptable & Steps & Acceptable & Steps \\
\midrule
Greedy DDA & $83.74\%$ & 20.47 & $85.38\%$ & 20.19 \\
Best fixed sequence & $88.54\%$ & 21.31 & $89.14\%$ & 21.20 \\
Exact adaptive planning & $91.39\%$ & 20.47 & $92.58\%$ & 20.19 \\
\bottomrule
\end{tabular*}
\end{table}

For the second calculation in Table~\ref{tab:exact-planning} we keep each selector fixed and
use the empirical label frequencies from 128 internal validation episodes per shift and probe
to weight the branches. Both calculations assume independent probe outcomes conditional
on the target and requested probes. The live results in Table~\ref{tab:robot-live} use new
rollouts and a separate scoring bank.

\subsection{Fine-tuning at a fixed success threshold}
\label{app:ppo}

All nine runs start from the same History-4 Panda checkpoint. PPO uses 2,048 environments,
20 steps per rollout, 244 updates of 40,960 steps, a constant learning rate of $3\times10^{-4}$,
32 minibatches, eight optimization epochs per update, and an update KL cutoff of $0.1$.
We evaluate 64 fresh 50-step episodes at update 0, every ten updates, and at the final update.
The first checkpoint reaching at least 70\% validation success receives 1,024 confirmation
episodes with new seeds. Only the starting policy on the reduced-scale shift qualifies.

Training across all nine runs totals 89,948,160 steps. Validation uses 748,800 more, and
the three confirmation batches use 153,600. The absence of a crossing on the delayed shifts
is specific to the tested initialization, optimizer, and training budget.

\subsection{Stress tests and first-probe abstention}
\label{app:gate}

The intermediate shift uses scale $0.875$, dropout $0.05$, and delay 2. The long-delay shift
uses scale $1$, zero dropout, and delay 8. The third shift combines scale $0.75$, dropout
$0.10$, and delay 4 with additive Gaussian observation noise of standard deviation $0.03$.
For each shift and probe we collect a separate bank of 64 lanes in each of three rounds.
A trial consumes the outcome indexed by its probe, round, and lane. The resulting 81 probe
jobs use 62,208 steps. The 27 policy evaluation jobs use 691,200 steps.

The filter uses only the first DDA probe, which runs the dropout controller. We scale each
feature by its median absolute deviation over the pooled fitting trajectories, floored at
$0.001$. For a trajectory $x$, let $s_\theta(x)$ be its mean Euclidean distance to the five
nearest fitting trajectories from shift $\theta$ in these scaled coordinates. For each shift,
128 separate calibration trajectories provide reference scores $s_{\theta,i}$. Define
\begin{equation}
 r_\theta(x)=\frac{1+\#\{i:s_{\theta,i}\geq s_\theta(x)\}}{129}.
 \label{eq:rank}
\end{equation}
We abstain immediately if $\max_{\theta\in\Theta_z}r_\theta(x)\leq 0.05$. The filter flags
59 of 192 unlisted trials, 54 of which would have produced wrong returns. It also flags
10 of 512 in-family trials, six of which would have produced acceptable choices. A flag on
a trial that would already have ended unresolved changes its cost without changing its final
status. These are empirical counts on the specified reset batches.

%% file: main.bbl
\begin{thebibliography}{22}
\providecommand{\natexlab}[1]{#1}
\providecommand{\url}[1]{\texttt{#1}}
\expandafter\ifx\csname urlstyle\endcsname\relax
  \providecommand{\doi}[1]{doi: #1}\else
  \providecommand{\doi}{doi: \begingroup \urlstyle{rm}\Url}\fi

\bibitem[Agarwal et~al.(2021)Agarwal, Schwarzer, Castro, Courville, and
  Bellemare]{agarwal2021}
Rishabh Agarwal, Max Schwarzer, Pablo~Samuel Castro, Aaron~C. Courville, and
  Marc~G. Bellemare.
\newblock Deep reinforcement learning at the edge of the statistical precipice.
\newblock In \emph{Advances in Neural Information Processing Systems},
  volume~34, pages 29304--29320, 2021.

\bibitem[Chen et~al.(2025)Chen, Xu, Dharmarajan, Cheng, Keutzer, Tomizuka,
  Vuong, and Goldberg]{chen2025rovi}
Lawrence~Yunliang Chen, Chenfeng Xu, Karthik Dharmarajan, Richard Cheng, Kurt
  Keutzer, Masayoshi Tomizuka, Quan Vuong, and Ken Goldberg.
\newblock {RoVi-Aug}: Robot and viewpoint augmentation for cross-embodiment
  robot learning.
\newblock In \emph{Proceedings of the 8th Conference on Robot Learning}, volume
  270 of \emph{Proceedings of Machine Learning Research}, pages 209--233, 2025.

\bibitem[Chernoff(1959)]{chernoff1959}
Herman Chernoff.
\newblock Sequential design of experiments.
\newblock \emph{The Annals of Mathematical Statistics}, 30\penalty0
  (3):\penalty0 755--770, 1959.
\newblock \doi{10.1214/aoms/1177706205}.

\bibitem[Degenne and Koolen(2019)]{degenne2019multiple}
R{\'e}my Degenne and Wouter~M. Koolen.
\newblock Pure exploration with multiple correct answers.
\newblock In \emph{Advances in Neural Information Processing Systems},
  volume~32, 2019.

\bibitem[Doshi et~al.(2025)Doshi, Walke, Mees, Dasari, and
  Levine]{doshi2025crossformer}
Ria Doshi, Homer~Rich Walke, Oier Mees, Sudeep Dasari, and Sergey Levine.
\newblock Scaling cross-embodied learning: One policy for manipulation,
  navigation, locomotion and aviation.
\newblock In \emph{Proceedings of the 8th Conference on Robot Learning}, volume
  270 of \emph{Proceedings of Machine Learning Research}, pages 496--512, 2025.

\bibitem[Ferns et~al.(2004)Ferns, Panangaden, and Precup]{ferns2004}
Norm Ferns, Prakash Panangaden, and Doina Precup.
\newblock Metrics for finite {Markov} decision processes.
\newblock In \emph{Proceedings of the 20th Conference on Uncertainty in
  Artificial Intelligence}, pages 162--169, 2004.

\bibitem[Finn et~al.(2017)Finn, Abbeel, and Levine]{finn2017}
Chelsea Finn, Pieter Abbeel, and Sergey Levine.
\newblock Model-agnostic meta-learning for fast adaptation of deep networks.
\newblock In \emph{Proceedings of the 34th International Conference on Machine
  Learning}, volume~70 of \emph{Proceedings of Machine Learning Research},
  pages 1126--1135, 2017.

\bibitem[Foster et~al.(2021)Foster, Kakade, Qian, and Rakhlin]{foster2021}
Dylan~J. Foster, Sham~M. Kakade, Jian Qian, and Alexander Rakhlin.
\newblock The statistical complexity of interactive decision making.
\newblock \emph{arXiv preprint arXiv:2112.13487}, 2021.

\bibitem[Foster et~al.(2023)Foster, Golowich, Qian, Rakhlin, and
  Sekhari]{foster2023}
Dylan~J. Foster, Noah Golowich, Jian Qian, Alexander Rakhlin, and Ayush
  Sekhari.
\newblock Model-free reinforcement learning with the decision-estimation
  coefficient.
\newblock In \emph{Advances in Neural Information Processing Systems},
  volume~36, 2023.

\bibitem[Garivier and Kaufmann(2016)]{garivier2016}
Aur{\'e}lien Garivier and Emilie Kaufmann.
\newblock Optimal best arm identification with fixed confidence.
\newblock In \emph{Proceedings of the 29th Conference on Learning Theory},
  volume~49 of \emph{Proceedings of Machine Learning Research}, pages
  998--1027, 2016.

\bibitem[Grimm et~al.(2020)Grimm, Barreto, Singh, and Silver]{grimm2020}
Christopher Grimm, Andre Barreto, Satinder~P. Singh, and David Silver.
\newblock The value equivalence principle for model-based reinforcement
  learning.
\newblock In \emph{Advances in Neural Information Processing Systems},
  volume~33, 2020.

\bibitem[Jones-Mccormick et~al.(2025)Jones-Mccormick, Jagannath, and
  Sen]{jonesmccormick2025}
Taj Jones-Mccormick, Aukosh Jagannath, and Subhabrata Sen.
\newblock Provable benefits of unsupervised pre-training and transfer learning
  via single-index models.
\newblock In \emph{Proceedings of the 42nd International Conference on Machine
  Learning}, volume 267 of \emph{Proceedings of Machine Learning Research},
  pages 28350--28376, 2025.

\bibitem[Kaufmann et~al.(2016)Kaufmann, Capp{\'e}, and Garivier]{kaufmann2016}
Emilie Kaufmann, Olivier Capp{\'e}, and Aur{\'e}lien Garivier.
\newblock On the complexity of best-arm identification in multi-armed bandit
  models.
\newblock \emph{Journal of Machine Learning Research}, 17\penalty0
  (1):\penalty0 1--42, 2016.

\bibitem[Rakelly et~al.(2019)Rakelly, Zhou, Finn, Levine, and
  Quillen]{rakelly2019}
Kate Rakelly, Aurick Zhou, Chelsea Finn, Sergey Levine, and Deirdre Quillen.
\newblock Efficient off-policy meta-reinforcement learning via probabilistic
  context variables.
\newblock In \emph{Proceedings of the 36th International Conference on Machine
  Learning}, volume~97 of \emph{Proceedings of Machine Learning Research},
  pages 5331--5340, 2019.

\bibitem[Russo and Van~Roy(2014)]{russo2014}
Daniel Russo and Benjamin Van~Roy.
\newblock Learning to optimize via information-directed sampling.
\newblock In \emph{Advances in Neural Information Processing Systems},
  volume~27, 2014.

\bibitem[Schulman et~al.(2017)Schulman, Wolski, Dhariwal, Radford, and
  Klimov]{schulman2017}
John Schulman, Filip Wolski, Prafulla Dhariwal, Alec Radford, and Oleg Klimov.
\newblock Proximal policy optimization algorithms.
\newblock \emph{arXiv preprint arXiv:1707.06347}, 2017.

\bibitem[Tahir et~al.(2025)Tahir, Ganguli, and Rotskoff]{tahir2025}
Javan Tahir, Surya Ganguli, and Grant~M. Rotskoff.
\newblock Features are fate: A theory of transfer learning in high-dimensional
  regression.
\newblock In \emph{Proceedings of the 42nd International Conference on Machine
  Learning}, volume 267 of \emph{Proceedings of Machine Learning Research},
  pages 58142--58168, 2025.

\bibitem[Tao et~al.(2024)Tao, Xiang, Shukla, Qin, Hinrichsen, Yuan, Bao, Lin,
  Liu, Chan, Gao, Li, Mu, Xiao, Gurha, Huang, Calandra, Chen, Luo, and
  Su]{tao2024}
Stone Tao, Fanbo Xiang, Arth Shukla, Yuzhe Qin, Xander Hinrichsen, Xiaodi Yuan,
  Chen Bao, Xinsong Lin, Yulin Liu, Tse-kai Chan, Yuan Gao, Xuanlin Li,
  Tongzhou Mu, Nan Xiao, Arnav Gurha, Zhiao Huang, Roberto Calandra, Rui Chen,
  Shan Luo, and Hao Su.
\newblock {ManiSkill3}: {GPU} parallelized robotics simulation and rendering
  for generalizable embodied {AI}.
\newblock \emph{arXiv preprint arXiv:2410.00425}, 2024.

\bibitem[Tao et~al.(2025)Tao, Xu, and You]{tao2025gbsm}
Zhenyu Tao, Wei Xu, and Xiaohu You.
\newblock A generalized bisimulation metric of state similarity between
  {Markov} decision processes: From theoretical propositions to applications.
\newblock In \emph{Advances in Neural Information Processing Systems},
  volume~38, 2025.

\bibitem[Taylor and Stone(2009)]{taylor2009}
Matthew~E. Taylor and Peter Stone.
\newblock Transfer learning for reinforcement learning domains: A survey.
\newblock \emph{Journal of Machine Learning Research}, 10:\penalty0 1633--1685,
  2009.

\bibitem[Tobin et~al.(2017)Tobin, Fong, Ray, Schneider, Zaremba, and
  Abbeel]{tobin2017}
Joshua Tobin, Rachel Fong, Alex Ray, Jonas Schneider, Wojciech Zaremba, and
  Pieter Abbeel.
\newblock Domain randomization for transferring deep neural networks from
  simulation to the real world.
\newblock In \emph{IEEE/RSJ International Conference on Intelligent Robots and
  Systems}, pages 23--30, 2017.
\newblock \doi{10.1109/IROS.2017.8202133}.

\bibitem[Zhu et~al.(2020)Zhu, Lin, Jain, and Zhou]{zhu2020}
Zhuangdi Zhu, Kaixiang Lin, Anil~K. Jain, and Jiayu Zhou.
\newblock Transfer learning in deep reinforcement learning: A survey.
\newblock \emph{arXiv preprint arXiv:2009.07888}, 2020.

\end{thebibliography}
